\pdfoutput=1
\documentclass{article}
\usepackage{lmodern}
\usepackage{arxiv}
\usepackage[T1]{fontenc}
\usepackage[numbers,sort&compress]{natbib}
\usepackage{amsmath,amssymb,amsthm,booktabs,graphicx,array,multirow,bm}
\usepackage{algorithm,algorithmic}
\usepackage{pifont,placeins}
\usepackage{tikz}
\usetikzlibrary{arrows.meta,decorations.pathreplacing}
\usepackage[hidelinks]{hyperref}
\hypersetup{pdftitle={NeuralOS: Exact Removal of Weight Programs by Deterministic Replay},
 pdfauthor={Adeyinka P. Adedigba, Daison Darlan, Zikun Guo, Rammohan Mallipeddi},
 pdfkeywords={Deterministic replay, machine unlearning, model editing, model maintenance, neural networks, weight-space programming}}
\newcommand{\doi}[1]{doi: \href{https://doi.org/#1}{\nolinkurl{#1}}}
\definecolor{ink}{HTML}{243746}
\definecolor{teal}{HTML}{09676B}
\definecolor{rust}{HTML}{AA492D}
\definecolor{gold}{HTML}{C8963E}
\definecolor{papergray}{HTML}{F3F5F6}
\newcommand{\Log}{\mathcal L}
\newcommand{\T}{\mathcal T_\pi}
\newcommand{\fl}{\mathrm{fl}_{32}}
\newcommand{\yes}{\textcolor{teal}{\ding{51}}}
\newcommand{\no}{\textcolor{rust}{\ding{55}}}
\newcommand{\some}{\textcolor{gold}{$\circ$}}
\newcommand{\pname}[1]{\textsf{#1}}

\newtheorem{theorem}{Theorem}
\newtheorem{proposition}{Proposition}
\newtheorem{corollary}{Corollary}
\theoremstyle{definition}
\newtheorem{definition}{Definition}
\theoremstyle{remark}
\newtheorem{remark}{Remark}

\title{NeuralOS: Exact Removal of Weight Programs by Deterministic Replay}

\author{%
Adeyinka P. Adedigba\\
Department of Artificial Intelligence\\
School of Electronics Engineering\\
Kyungpook National University\\
Daegu 41544, Republic of Korea\\
\texttt{adeyinka.adedigba@knu.ac.kr}
\And
Daison Darlan\\
Department of Artificial Intelligence\\
School of Electronics Engineering\\
Kyungpook National University\\
Daegu 41544, Republic of Korea\\
\texttt{darlan.daison@knu.ac.kr}
\AND
Zikun Guo\\
School of Autonomous Driving\\
Xinwei Institute of Artificial Intelligence\\
China\\
\texttt{gzk798412226@gmail.com}
\And
Rammohan Mallipeddi\thanks{Corresponding author. The supplementary material follows the references.}\\
Department of Artificial Intelligence\\
School of Electronics Engineering\\
Kyungpook National University\\
Daegu 41544, Republic of Korea\\
\texttt{mallipeddi@knu.ac.kr}
}
\date{}
\renewcommand{\headeright}{A Preprint}
\renewcommand{\undertitle}{A Preprint}
\renewcommand{\shorttitle}{NeuralOS: Exact Removal of Weight Programs by Deterministic Replay}

\newcommand{\cOneClean}{+13.83}
\newcommand{\cOneFresh}{76.25}
\newcommand{\cOneGain}{+15.63}
\newcommand{\cOneHigh}{+15.94}
\newcommand{\cOneLow}{+15.33}

\newcommand{\cOneN}{10,000}

\begin{document}
\maketitle

\begin{abstract}
Weight-space programming instills a capability in a trained network by executing a \emph{weight program} that reads the current weights and returns a parameter update. Once several programs are installed, removing an earlier one becomes ill-defined: later updates were computed from weights that the removed program had edited, so subtracting its update leaves \emph{stale} successors. We present NeuralOS, a runtime that treats a trained network as a machine hosting weight programs.  NeuralOS maintains an installation log of raw updates, materializes parameters from that log, allocates function-preserving free units, enforces ownership-based admission policies, and removes a program by \emph{deterministic prefix replay}: it restores the unaffected prefix and resubmits every surviving request.  We define a removal to be correct when it yields the state that a fresh installation of the surviving requests would produce, and prove that replay reproduces this state exactly (weights, ownership map, and admission decisions). Empirically, replay matched an independent fresh installation in all 23 lifecycle removals on a vision transformer and all 60 two-program removals on a vision transformer and a residual network, whereas simply dropping the removed update matched only at the final empty state. For linear editors, the discrepancy admits a closed-form explanation: a stale contrast edit retains the projected residual of the removed filter, while a stale denoising edit equals the requested edit, scaled by the withdrawn program's gain. Hence, accuracy alone cannot certify a removal, write-location overlap cannot justify skipping replay, and exact, auditable removal is achievable.
\end{abstract}


\section{Introduction}
Neural networks are increasingly maintained after deployment rather than retrained. Model editors rewrite selected parameters to correct specific behaviors \cite{rome,memit}, task vectors add or subtract capabilities by weight arithmetic \cite{taskarith,ties}, and adapters attach low-rank updates that can be loaded on demand \cite{lora}. A recent line of work goes one step further and makes the edit itself \emph{executable}. In weight-space programming, a language model writes a short program that reads the weights of a trained network, optionally inspects a small sample of evidence, and returns a numerical update. The program, not the language model, is the artifact that is kept and rerun \cite{weightcode,weightbench,wspscope}. Because the program measures the network it is given, the same source code adapts to different checkpoints, seeds, or architectures.

This adaptivity creates a maintenance problem that fixed edits do not have. Suppose that a deployed classifier has received two programs: $A$, which makes it robust to sensor noise, and then $B$, which makes it robust to low contrast. $B$ was executed on weights that already contained $A$. If $A$ must later be withdrawn (because it is found faulty, or no longer licensed), what should happen to $B$? The answers currently found in the literature can be summarized as follows (all of which are generally wrong):

\begin{itemize}
\item \emph{Roll-back} to the checkpoint before $A$, which also deletes $B$, a request that remains in force.
\item \emph{Undo in place} by subtracting $A$'s update from the current weights. This fails because floating-point addition is not invertible, so the result differs from every state the network has been in.
\item \emph{Drop $A$ from the recorded sum} is numerically clean yet retains the update that $B$ computed while observing $A$. We call such an update \emph{stale}.
\end{itemize}

\begin{figure}[!t]
\centering
\resizebox{\textwidth}{!}{%
\begin{tikzpicture}[x=1cm,y=1cm,font=\fontsize{8}{9.5}\selectfont\sffamily,
 card/.style={draw=ink!45,rounded corners=2.5pt,fill=white,align=left,inner sep=4pt,text width=#1},
 stepnum/.style={circle,fill=ink,text=white,inner sep=1.1pt,font=\scriptsize\sffamily\bfseries,minimum size=3.6mm},
 go/.style={-{Stealth[length=1.7mm]},draw=ink,line width=.6pt},
 bad/.style={draw=rust,fill=rust!7}, good/.style={draw=teal,fill=teal!8}]
\node[anchor=west,font=\small\sffamily\bfseries,text=rust] at (0,3.80) {Case A: the stale write destroys the classifier};
\node[anchor=west,text=ink!75] at (0,3.44) {ViT-Lite (seed 100), history N3$\,\to\,$C1, 10{,}000 CIFAR-10 test images};
\node[card=2.42cm,anchor=north west] (a1) at (0,2.92) {\textbf{Base} $\theta_0$\\ contrast\hfill 58.80\%};
\node[card=2.42cm,anchor=north west] (a2) at (2.95,2.92) {\textbf{Install N3}\\ a noise editor\\ rewrites the stem\\ and 12 MLP units};
\node[card=2.42cm,anchor=north west] (a3) at (5.9,2.92) {\textbf{Install C1}\\ a contrast editor\\ \emph{reads} the edited\\ weights and writes};
\node[stepnum] at (a1.north west) {1}; \node[stepnum] at (a2.north west) {2}; \node[stepnum] at (a3.north west) {3};
\draw[go] (a1.east|-a2.east)--(a2.west|-a2.east); \draw[go] (a2.east)--(a3.west|-a2.east);
\node[anchor=west,font=\fontsize{8}{9.5}\selectfont\sffamily\bfseries] (a4t) at (0.25,1.02) {Remove N3, keep C1.\quad Two ways to do it:};
\node[stepnum] at (0,1.02) {4};
\node[card=3.95cm,bad,anchor=north west] (a4a) at (0,.72) {\textbf{Drop N3 from the sum}\\ {\scriptsize C1's old write stays}\\[1pt]
 contrast\hfill \textbf{9.82\%}\\ clean\hfill \textbf{14.94\%}\\[1pt] {\scriptsize 9{,}118 of 10{,}000 predictions differ from a fresh install of C1}};
\node[card=3.95cm,good,anchor=north west] (a4b) at (4.37,.72) {\textbf{NeuralOS: replay C1}\\ {\scriptsize C1 runs again on the restored base}\\[1pt]
 contrast\hfill \textbf{76.25\%}\\ clean\hfill \textbf{88.58\%}\\[1pt] {\scriptsize weights are bit-identical to a fresh install of C1 alone}};
\begin{scope}[xshift=9.25cm]
\node[anchor=west,font=\small\sffamily\bfseries,text=teal] at (0,3.80) {Case B: the stale write looks \emph{better}};
\node[anchor=west,text=ink!75] at (0,3.44) {ResNet-20 (seed 100), history C4$\,\to\,$N6, same test images};
\node[card=2.42cm,anchor=north west] (b1) at (0,2.92) {\textbf{Base} $\theta_0$\\ noise\hfill 23.71\%};
\node[card=2.42cm,anchor=north west] (b2) at (2.95,2.92) {\textbf{Install C4}\\ scales the input\\ kernel's contrast\\ by $\gamma=1.38$};
\node[card=2.42cm,anchor=north west] (b3) at (5.9,2.92) {\textbf{Install N6}\\ a noise editor fits\\ a filter update from\\ the scaled kernel};
\node[stepnum] at (b1.north west) {1}; \node[stepnum] at (b2.north west) {2}; \node[stepnum] at (b3.north west) {3};
\draw[go] (b1.east|-b2.east)--(b2.west|-b2.east); \draw[go] (b2.east)--(b3.west|-b2.east);
\node[anchor=west,font=\fontsize{8}{9.5}\selectfont\sffamily\bfseries] at (0.25,1.02) {Remove C4, keep N6.\quad Two ways to do it:};
\node[stepnum] at (0,1.02) {4};
\node[card=3.95cm,bad,anchor=north west] (b4a) at (0,.72) {\textbf{Drop C4 from the sum}\\ {\scriptsize N6's old write stays}\\[1pt]
 noise\hfill \textbf{47.54\%}\\[1pt] {\scriptsize the kept write is $1.383\times$ the fresh one: the removed gain $\gamma$ survives inside N6;\; 3{,}011 predictions differ}};
\node[card=3.95cm,good,anchor=north west] (b4b) at (4.37,.72) {\textbf{NeuralOS: replay N6}\\ {\scriptsize N6 runs again on the restored base}\\[1pt]
 noise\hfill \textbf{44.33\%}\\[1pt] {\scriptsize the model the surviving request actually specifies; bit-identical to a fresh install of N6}};
\end{scope}
\draw[ink!25,line width=.5pt] (8.82,3.95)--(8.82,-1.52);
\end{tikzpicture}}
\caption{Two removals from our experiments, followed step by step. In both, a later program computed its update on weights that an earlier program had edited, and the earlier program is then withdrawn. \textbf{Case~A:} keeping the later program's old (\emph{stale}) write collapses contrast accuracy from 76.25\% to 9.82\% and clean accuracy from 88.58\% to 14.94\%. \textbf{Case~B:} the stale write scores 3.21 points \emph{higher} than the requested model while disagreeing with it on 3{,}011 of 10{,}000 test images; Section~\ref{sec:mechanism} shows that it is the fresh write multiplied by the gain of the program that was supposedly removed. Accuracy therefore cannot certify a removal in either direction. NeuralOS replays the surviving program through the ordinary installer and reproduces a fresh installation bit for bit. The two cases are the largest loss in the seed-100 C1 panel and the largest disagreement count in the matched ResNet-20 panel.}
\label{fig:cases}
\end{figure}
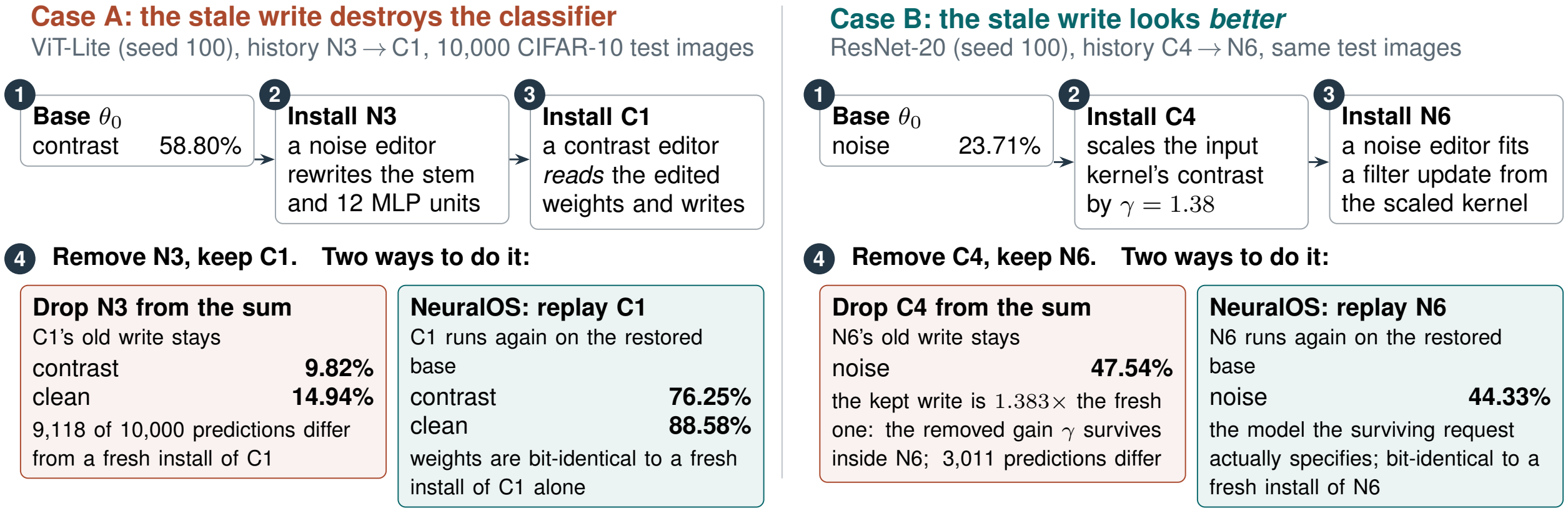

Fig.~\ref{fig:cases} illustrates two removals from our experiments. In Case A, a contrast program on a vision transformer was executed after a noise program, which was then removed. Keeping its stale update drives contrast accuracy from 76.25\% to 9.82\% and clean accuracy from 88.58\% to 14.94\%. In Case B, on a residual network, the stale model is \emph{more} accurate than the correct one (47.54\% versus 44.33\%), so a validation set would prefer it. Yet the two models disagree on 3{,}011 of 10{,}000 test images, and we show in Section~\ref{sec:mechanism} that the stale update equals the requested update multiplied by 1.38, the gain of the supposedly removed program. The removed program is still acting through its successor.

These observations motivate the central claim of this article: \emph{removal must be defined by provenance, not by accuracy}. We define the correct outcome of removing $A$ as the state that arises when the surviving requests are installed afresh, in their original order, starting from the unedited base model.  Every surviving program is therefore re-run on the weights it would actually observe and is re-subjected to the admission policy that would apply at that moment. A surviving request may write different values, choose different units, or be refused. Accuracy on a held-out set is a consequence of that state and cannot stand in for it, in either direction.

We present \textbf{NeuralOS}, a runtime that manages a trained network as a machine that hosts weight programs, analogous to how an operating system manages memory for processes. NeuralOS provides four mechanisms (Fig.~\ref{fig:overview}): an \emph{installation log} from which parameters are materialized, \emph{memory allocation} by function-preserving growth, an \emph{ownership map} with admission policies, and \emph{uninstallation by deterministic prefix replay}. Our contributions are:

\begin{enumerate}
\item \textbf{A removal contract for executable edits.} We formalize program histories and admission policies, define correct removal by the fresh-installation reference, and isolate three failure modes of naive removal: floating-point residue, stale successors, and bypassed admission.

\item \textbf{NeuralOS and exact removal.} We design a runtime that combines an installation log, function-preserving allocation, and ownership-based admission. We prove that deterministic prefix replay reproduces the weights, ownership, and admission outcomes of a fresh installation (Theorem~\ref{thm:replay}). We also supply a sufficient condition for reusing a recorded update (see Section~\ref{sec:method}).

\item \textbf{A closed-form characterization of stale error.} For linear editors, we derive \emph{trace} and \emph{amplification} laws that predict what a stale update retains from the removed program. The predictions agree with measurement to a relative residual below $10^{-14}$ and explain how a stale model can gain accuracy (Sections~\ref{sec:method} and~\ref{sec:mechanism}).

\item \textbf{Empirical validation on two architectures.} Replay matched an independently constructed fresh installation in all 83 tested removals on ViT-Lite and ResNet-20, whereas simply dropping the removed update matched only at the final, empty state. Across 90 ordered program pairs and four additional trained bases, severe losses concentrate in a few recurring histories,  accuracy tolerances conceal hundreds of changed predictions, and neither free capacity nor disjoint write locations makes skipping replay safe.

\end{enumerate}
\section{Related Work}
\label{sec:related}

\subsection{Model Editing and Weight-Space Programming}

Model editing modifies selected parameters to alter specific behaviors. Locate-then-edit methods compute low-rank parameter updates \cite{rome,memit}, hypernetwork-based methods predict updates from gradients \cite{mend}, and memory-based methods preserve the base model while routing edited inputs through external memory \cite{serac2022,grace}. Sequential edits can degrade general capabilities or induce model collapse \cite{editharms,butterfly}, motivating null-space and regularized approaches \cite{alphaedit2025}. While these methods primarily address the safe accumulation of edits, NeuralOS addresses the complementary problem of removing an edit on which subsequent edits may depend.

Weight-space programming represents edits as executable programs. WeightCode generates programs that inspect a network and produce parameter updates, demonstrating transfer across seeds and architectures \cite{weightcode}. Subsequent studies investigate their effectiveness, generalizability, and security \cite{weightbench,wspscope,adedigba2026actionable,iwibench,wspreplicate,wspbackdoor}. NeuralOS extends this paradigm to sequential installation, isolation, and removal. Closely related, owned edits achieve exact withdrawal through typed, gated units reserved for individual declarations \cite{ownededits}. NeuralOS considers a less restrictive setting in which programs may access shared parameters and evidence, and dynamically select locations for modifications.

\subsection{Machine Unlearning}

Machine unlearning aims to remove the influence of training data from a model. Retraining-based methods such as SISA reduce computational costs through data partitioning \cite{sisa}, while DeltaGrad exploits stored training information \cite{deltagrad2020,guo2025cluster}. Approximate methods seek to reproduce or approximate the effects of retraining through parameter modifications \cite{tarun2024,xu2025target}. NeuralOS adopts the counterfactual principle underlying unlearning but applies it to executable installation requests rather than training samples. Unlike data unlearning, the trained base remains fixed, and removal requires re-executing only dependent editors rather than retraining the network.

\subsection{Task Arithmetic, Merging, and Adapters}

Task vectors \cite{taskarith}, model merging \cite{ties,chen2026merging}, and adapters \cite{houlsby2019,lora,shi2026loldu} represent capabilities through stored parameter tensors. When these tensors are fixed and independently computed, removal reduces to excluding the corresponding component. In NeuralOS, however, updates are generated by executing programs on the current model. Removing an update and recomputing its successors are therefore distinct operations (Section~\ref{sec:formulation}). Similar dependencies arise when adapters are trained on previously merged models.

\subsection{Isolation and Growth in Continual Learning}

Continual learning mitigates interference through regularization \cite{liu2023behavior}, parameter allocation \cite{peng2022anpsc}, and capacity expansion \cite{jiang2026rne,adeshina2022bag,parisi2019}. NeuralOS incorporates parameter ownership and function-preserving growth to reduce installation interference. However, ownership captures write locations rather than computational dependencies. Consequently, parameter isolation can mitigate interference without guaranteeing exact removal.



Table~\ref{tab:compare} contrasts NeuralOS with alternative removal mechanisms.

\begin{table}[!t]
\centering\footnotesize
\caption{Comparison of removal mechanisms. \yes: supported; \some: supported under restrictions; \no: not generally supported; --: not applicable. Exactness refers to equivalence with the corresponding fresh-execution reference.}
\label{tab:compare}
\setlength{\tabcolsep}{5.5pt}
\begin{tabular}{@{}lccccc@{\hspace{2.2em}}}
\toprule
Route & \rlap{\rotatebox{55}{Retains successors}} & \rlap{\rotatebox{55}{No numerical residue}} & \rlap{\rotatebox{55}{Recomputes dependents}} & \rlap{\rotatebox{55}{Re-checks admission}} & \rlap{\rotatebox{55}{Exact removal}} \\
\midrule
Checkpoint rollback & \no & \yes & \no & \no & \some \\
In-place undo & \yes & \no & \no & \no & \no \\
Task-vector removal \cite{taskarith} & \yes & \some & \no & \no & \some \\
External edit memory \cite{serac2022,grace} & \yes & \yes & \no & -- & \some \\
Owned units \cite{packnet,ownededits} & \yes & \some & \no & -- & \some \\
Exact data unlearning \cite{sisa} & \some & \some & \yes & -- & \some \\
\textbf{NeuralOS (prefix replay)} & \yes & \yes & \yes & \yes & \yes \\
\bottomrule
\end{tabular}
\end{table}
\section{Problem Formulation}
\label{sec:formulation}
\subsection{Weight Programs and Histories}

Let $\theta_0\in\mathbb R^{p}$ denote the parameters of a trained network, a \emph{weight program} is a deterministic procedure
\begin{equation}
 P:\ (\theta,E)\ \longmapsto\ \Delta\in\mathbb R^{p}
\end{equation}
that reads the current parameters $\theta$ and an evidence set $E$ and returns an additive update. The evidence comprises whatever the program's interface is allowed to observe: a few hundred corrupted images with labels, a clean replay set, the predictions of the current model, or nothing at all. The evidence may itself depend on the weights $E=\mathcal E_P(\theta)$, for instance, when the program is shown examples that the current model misclassifies. A program can therefore depend on the current network through three channels: the weights it reads, the evidence it generates, and any internal forward passes.

A \emph{request} asks the runtime to install one program. The runtime is configured with an admission policy $\pi$ that may modify or refuse a proposal. We represent the machine state as $s=(\Log,\Omega)$, where $\Log=\big((P_1,\Delta_1,U_1),\ldots,(P_n,\Delta_n,U_n)\big)$ is the ordered log of accepted requests, each recorded with its effective update $\Delta_j$ and owned units $U_j$. $\Omega$ is the ownership map induced by $\Log$ and $\theta(s)$ denotes the parameters materialized from the log of $s$. A \emph{history} is the sequence of accepted requests $(P_1,\ldots,P_n)$.

\begin{definition}[Installer transition]
The installer is the map $\T:(s,P)\mapsto(s',o)$ that supplies the materialized parameters $\theta(s)$ and the corresponding evidence $\mathcal E_P(\theta(s))$ to $P$, applies policy $\pi$ to the resulting proposal, and returns an outcome $o\in\{\textsc{installed},\textsc{rejected},\textsc{limit}\}$. If $o=\textsc{installed}$, then $s'$ extends the log of $s$ by one record; otherwise, $s'=s$.
\end{definition}

\begin{definition}[Fresh-installation reference]
Let $(P_1,\ldots,P_n)$ be a valid history on base $\theta_0$, and let $k$ be the index of the request to be removed. The \emph{reference state} $s^\star_{-k}$ is obtained by applying $\T$ to the requests $P_1,\ldots,P_{k-1},P_{k+1},\ldots,P_n$ in this order, starting from the empty log on $\theta_0$. A removal procedure is \emph{exact} if it returns a state whose materialized parameter bytes, ownership map, and suffix admission outcomes equal those of $s^\star_{-k}$.
\end{definition}

The reference deliberately reruns the admission process. A request that was previously accepted may be refused in $s^\star_{-k}$ if it remains in the log; for example, its recomputed update may exceed an edit limit when applied to the restored weights. The reference also considers only requests recorded in the accepted log. Historically refused requests are not reinstated, as doing so would require a record of every submission and an explicit resubmission rule.

\subsection{Three Failure Modes of Naive Removal}
Write the history as $(H,A,B_1,\ldots,B_m)$, where $A$ is the request to be removed, $H$ is the prefix before it, and $B_1,\ldots,B_m$ are its successors.

\paragraph{(1) Floating-point residue:} An in-place editor stores only the current parameters $\fl(\theta+\Delta_A)$, where $\fl(\cdot)$ denotes single-precision rounding, and attempts to undo $A$ by computing $\fl(\fl(\theta+\Delta_A)-\Delta_A)$, which in general is not $\theta$. Although the numerical error is minute, the obtained state was never produced by any legitimate installation, so a parameter hash can no longer identify it.

\paragraph{(2) Stale successors:} \emph{Stale removal} discards the record of $A$ while retaining the recorded successor updates, yielding $\fl\big(\theta(H)+\sum_i\Delta_{B_i}\big)$ where each $\Delta_{B_i}$ was computed in the presence of $A$. For a single successor $B$ and identical evidence, the stale and the correct update differ by
\begin{equation}
 h_B \;=\; d_B\big(\theta(H)+\Delta_A\big)-d_B\big(\theta(H)\big),
 \label{eq:stale-error}
\end{equation}
where $d_B(\theta)=P_B(\theta,E)$. This error is unrelated to rounding and can be as large as the update itself.

\paragraph{(3) Bypassed admission:} Recomputing the successor updates is not sufficient. A procedure that installs the recomputed updates without the protection and limit checks, or that recomputes $B_1$ while the old write of $B_2$ is still materialized, can produce a state that no sequential installation under $\pi$ could reach.

\subsection{Evaluation Criteria}
We compare a removal procedure with the reference at three levels: whether the state is exact, how many predictions change, and whether the change is severe.

\emph{1.) State:} We test equality of the materialized parameter bytes, the per-program unit assignments, and the outcomes $o$ of the surviving suffix.

\emph{2.) Predictions:} For $n$ evaluation images, let $F_i$ and $S_i$ be the classes predicted by the fresh and the stale model, and let $y_i$ be the ground-truth label. Let $L=\sum_i\mathbf 1[F_i=y_i\neq S_i]$ count the images that only the fresh model classifies correctly, and $W=\sum_i\mathbf 1[S_i=y_i\neq F_i]$ those that only the stale model classifies correctly. We report the number of changed predictions $D$ and the signed accuracy gap $g$,
\begin{equation}
 D=\sum_{i=1}^{n}\mathbf 1[F_i\neq S_i],\qquad g=\frac{100\,(L-W)}{n}.
 \label{eq:metrics}
\end{equation}
A positive $g$ indicates that stale removal cost accuracy. Since $L+W\le D$, we always have $|g|\le 100D/n$, but $D$ can be large when $g$ is near zero, since opposite changes cancel and switches between two incorrect labels never enter $g$ at all.

\emph{3.) Severity:} Prior to scoring the replication studies, we fixed the threshold for a \emph{severe loss} at $g\ge 10$ percentage points (pp) on the surviving program's own target condition.

\section{NeuralOS}
\label{sec:method}
\begin{figure}[!t]
\centering
\resizebox{\textwidth}{!}{%
\begin{tikzpicture}[x=1cm,y=1cm,font=\fontsize{8}{9.5}\selectfont\sffamily,
 box/.style={draw=ink!55,rounded corners=2pt,fill=papergray,align=center,minimum height=.74cm,inner xsep=4pt},
 stage/.style={draw=ink!55,rounded corners=2pt,fill=white,align=center,minimum height=.95cm,text width=1.86cm,inner sep=2pt},
 go/.style={-{Stealth[length=1.7mm]},draw=ink,line width=.6pt},
 lab/.style={font=\scriptsize\sffamily,text=ink!75,align=center}]
\node[font=\small\sffamily\bfseries,anchor=west] at (0,4.25) {(a) Machine state};
\node[box,minimum width=1.5cm,fill=ink!12] (base) at (.85,3.35) {base $\theta_0$\\[-1pt]{\scriptsize float64 copy}};
\node[box,minimum width=1.25cm,fill=teal!10,draw=teal] (d1) at (2.62,3.35) {$\Delta_1$\\[-1pt]{\scriptsize $U_1$}};
\node[box,minimum width=1.25cm,fill=teal!10,draw=teal] (d2) at (4.07,3.35) {$\Delta_2$\\[-1pt]{\scriptsize $U_2$}};
\node[box,minimum width=1.25cm,fill=teal!10,draw=teal] (d3) at (5.52,3.35) {$\Delta_3$\\[-1pt]{\scriptsize $U_3$}};
\node[lab,anchor=west] at (1.95,3.93) {installation log $\Log$ (updates, units, order)};
\node[lab] at (1.735,3.35) {$+$}; \node[lab] at (3.345,3.35) {$+$}; \node[lab] at (4.795,3.35) {$+$};
\node[box,minimum width=5.9cm,fill=white] (mat) at (3.15,2.15) {materialize: $\theta(\Log)=\mathrm{fl}_{32}\big(\theta_0+\sum_{j\in\Log}\Delta_j\big)$};
\draw[go] (base.south)--(base.south|-mat.north); \draw[go] (d1.south)--(d1.south|-mat.north);
\draw[go] (d2.south)--(d2.south|-mat.north); \draw[go] (d3.south)--(d3.south|-mat.north);
\node[lab,anchor=west] at (0.1,1.32) {memory map of one MLP block (hidden units)};
\foreach \i/\c in {0/papergray,1/teal!45,2/papergray,3/papergray,4/rust!45,5/papergray,6/teal!45,7/papergray,8/gold!60,9/papergray,10/papergray,11/rust!45,12/papergray,13/papergray}
  \filldraw[fill=\c,draw=ink!45] (0.1+\i*.3,.72) rectangle ++(.3,.36);
\foreach \i in {14,...,19} \filldraw[fill=white,draw=ink!45,densely dashed] (0.1+\i*.3,.72) rectangle ++(.3,.36);
\draw[decorate,decoration={brace,mirror,amplitude=3pt},ink!70] (0.1,.64)--(4.3,.64) node[midway,below=3pt,lab]{512 trained units};
\draw[decorate,decoration={brace,mirror,amplitude=3pt},ink!70] (4.3,.64)--(6.1,.64) node[midway,below=3pt,lab]{$G$ zero units (\texttt{grow})};
\filldraw[fill=teal!45,draw=ink!45] (0.1,-.42) rectangle ++(.22,.22); \node[lab,anchor=west] at (.33,-.31) {owned by $P_1$};
\filldraw[fill=rust!45,draw=ink!45] (2.0,-.42) rectangle ++(.22,.22); \node[lab,anchor=west] at (2.23,-.31) {$P_2$};
\filldraw[fill=gold!60,draw=ink!45] (3.0,-.42) rectangle ++(.22,.22); \node[lab,anchor=west] at (3.23,-.31) {$P_3$};
\filldraw[fill=papergray,draw=ink!45] (4.0,-.42) rectangle ++(.22,.22); \node[lab,anchor=west] at (4.23,-.31) {shared / free};
\begin{scope}[xshift=6.75cm]
\node[font=\small\sffamily\bfseries,anchor=west] at (0,4.25) {(b) The installer: one transition $\mathcal T_\pi$ for every request};
\node[stage] (s1) at (1.05,3.2) {\textbf{1}\; serve\\ $\theta(\Log)$ and evidence $E$};
\node[stage] (s2) at (3.3,3.2) {\textbf{2}\; run program\\ $\Delta=P(\theta,E)$\\ {\scriptsize sandboxed}};
\node[stage] (s3) at (5.55,3.2) {\textbf{3}\; protect\\ {\scriptsize \texttt{none} / \texttt{mask} / \texttt{reject}} on owned units};
\node[stage] (s4) at (7.8,3.2) {\textbf{4}\; edit limits\\ {\scriptsize changed fraction, relative norm}};
\node[stage,fill=teal!10,draw=teal] (s5) at (10.05,3.2) {\textbf{5}\; append\\ $(P,\Delta,U)$ to $\Log$};
\draw[go] (s1)--(s2); \draw[go] (s2)--(s3); \draw[go] (s3)--(s4); \draw[go] (s4)--(s5);
\draw[go,rust] (s3.south)--++(0,-.38) coordinate (r3);
\draw[go,rust] (s4.south)--++(0,-.38) coordinate (r4);
\path (r3)--(r4) node[midway,below,lab,text=rust]{refused: log unchanged};
\node[font=\small\sffamily\bfseries,anchor=west] at (0,1.52) {(c) \texttt{uninstall}$(A)$ on the history $(H,A,B_1,B_2)$};
\node[box,minimum width=1.2cm,fill=ink!12] (h) at (.72,.6) {$H$};
\node[box,minimum width=1.0cm,fill=rust!10,draw=rust] (a) at (2.02,.6) {$A$};
\node[box,minimum width=1.2cm] (b1) at (3.32,.6) {$\Delta_{B_1}^{\rm old}$};
\node[box,minimum width=1.2cm] (b2) at (4.72,.6) {$\Delta_{B_2}^{\rm old}$};
\draw[rust,line width=.9pt] (a.south west)--(a.north east) (a.north west)--(a.south east);
\node[lab,text=rust,anchor=west] at (5.45,.6) {\textbf{stale removal}: drop $A$, keep the old suffix writes};
\node[box,minimum width=1.2cm,fill=ink!12] (hh) at (.72,-.42) {$H$};
\node[box,minimum width=3.0cm,fill=teal!10,draw=teal] (r1) at (3.1,-.42) {$\mathcal T_\pi(B_1)$ on $\theta(H)$};
\node[box,minimum width=3.4cm,fill=teal!10,draw=teal] (r2) at (6.75,-.42) {$\mathcal T_\pi(B_2)$ on the new state};
\draw[go] (hh)--(r1); \draw[go] (r1)--(r2);
\node[lab,text=teal!70!black,anchor=west] at (8.6,-.42) {\textbf{prefix replay}\\ (Algorithm~\ref{alg:uninstall})};
\end{scope}
\end{tikzpicture}}
\caption{NeuralOS at a glance. (a) The machine never edits weights in place. It keeps the trained base and an ordered log of raw updates with the hidden units each program owns, and materializes parameters as a float64 sum rounded once to float32. \texttt{grow} appends function-preserving zero units that later programs can claim. (b) Every request, original or replayed, passes through the same five-stage installer; a refusal leaves the accepted log untouched. (c) Dropping a log entry keeps successor writes that were computed against the removed program. Prefix replay discards those writes and re-submits each surviving request to the installer in order, so later requests see the decisions made for earlier ones.}
\label{fig:overview}
\end{figure}
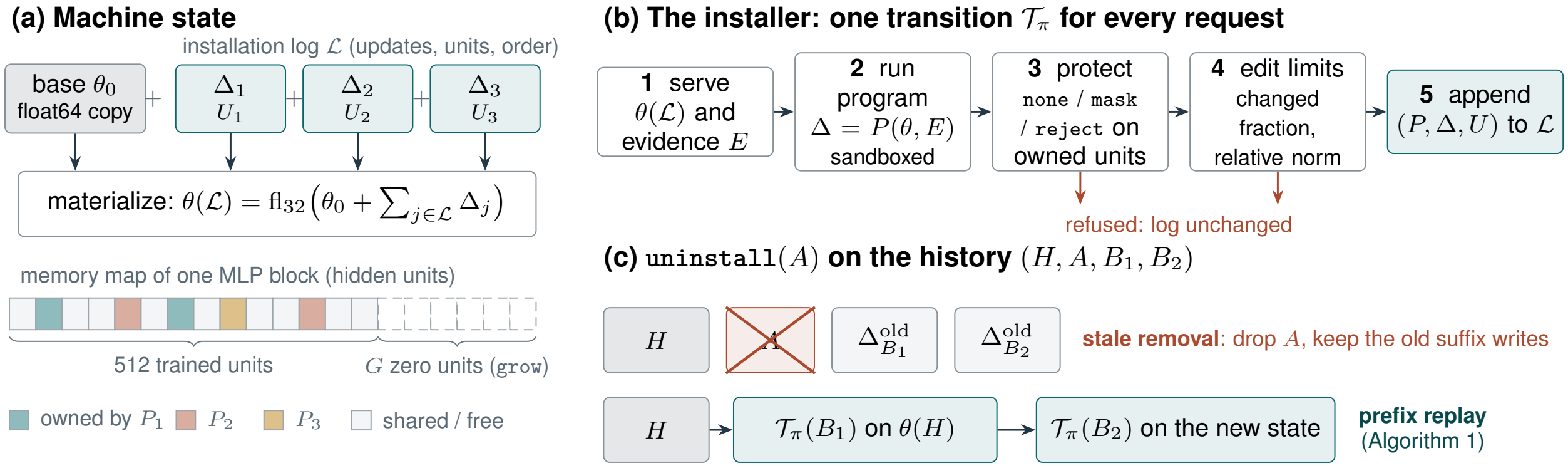
NeuralOS operates on a trained neural network through three operations: \texttt{grow}, \texttt{install}, and \texttt{uninstall}, complemented by a read-only memory map. Fig.~\ref{fig:overview} illustrates the overall architecture; the remainder of this section describes its underlying mechanisms and theoretical guarantees.

\subsection{Logged State and Materialization}
Rather than modifying parameters in place, NeuralOS retains the base parameters $\theta_0$ and stores each admitted update in double precision. The parameters exposed to programs and used for inference are materialized on demand as
\begin{equation}
    \theta(\Log)=\fl\Big(\theta_0+\sum_{j\in\Log}\Delta_j\Big),
    \label{eq:state}
\end{equation}
where the summation is performed sequentially in log order using float64 arithmetic, and $\fl$ denotes a single rounding to float32. Each record $r_j=(P_j,\Delta_j,U_j)$ comprises the program $P_j$, its effective update $\Delta_j$ after admission, and the set of units $U_j$ modified by the update. The ownership map is reconstructed deterministically from the ordered records.

\begin{proposition}[Log reconstruction]
\label{prop:log}
For a fixed allocation environment, materializing any accepted log prefix $\Log'$ of $\Log$ yields parameters bitwise identical to those obtained when $\Log'$ was the current log. Consequently, removing the most recent request exactly restores the preceding parameter state.
\end{proposition}

\begin{proof}
Materialization is a deterministic function of $\theta_0$ and the ordered records in $\Log'$. Since neither is modified by subsequent installations, evaluating \eqref{eq:state} under the same numerical environment reproduces the original parameter representation exactly.
\end{proof}

Proposition~\ref{prop:log} eliminates failure mode~1 by construction. However, it does not address failure mode~2, since materializing $\Log\setminus\{A\}$ retains stale updates computed in the presence of $A$. Although the direct contribution of $A$ is removed, its indirect influence on subsequent state-dependent updates may persist.

\subsection{Memory Allocation by Function-Preserving Growth}
A transformer MLP block computes $W_2\,\sigma(W_1h+b_1)+b_2$. We define a \emph{unit} as the triplet comprising the $i$th row of $W_1$, the $i$th entry of $b_1$, and the $i$th column of $W_2$. The operation \texttt{grow}$(G)$ appends $G$ units to each block, initializing their input rows, biases, and output columns to zero. The base parameters and all logged updates are correspondingly zero-padded, preserving their alignment with the expanded parameter space.

\begin{proposition}[Function-preserving growth]
\label{prop:grow}
Under exact arithmetic, \texttt{grow}$(G)$ preserves the network function for all inputs.
\end{proposition}

\begin{proof}
For an elementwise activation $\sigma$, each newly allocated unit contributes $W_2[:,i]\,\sigma(\cdot)=0$ to the block output, irrespective of its activation. Since the contributions of existing units remain unchanged, the expanded network computes the original function \cite{net2net,morphism}.
\end{proof}

The implementation additionally verifies the claim numerically at every call: growth is aborted if the maximum absolute logit change on a fixed set of 200 images exceeds $10^{-4}$ (the observed change was zero in every recorded invocation).  The newly allocated units provide additional capacity for incoming programs without requiring modifications to previously occupied units; whether programs actually exploit them is examined empirically in Section~\ref{sec:isolation}.

\subsection{Ownership and Admission Policies}
NeuralOS assigns unit ownership according to a first-writer convention. A unit is \emph{owned} by the program whose admitted update changed its row, bias or column.  Parameters without unit-level structure, including convolutional parameters, normalization parameters, embeddings, output biases, and classifier parameters, remain shared and additive. When a proposal modifies units owned by another program, the admission policy $\pi$ determines the outcome:

\begin{itemize}
    \item \texttt{none}: permit conflicting modifications without transferring ownership;
    \item \texttt{mask}: the conflicting rows, bias entries, and columns of the proposal are zeroed, and the rest is admitted;
    \item \texttt{reject}: reject the entire request.
\end{itemize}

Let $\widehat{\Delta}_j$ denote the original proposal and $\Delta_j$ the effective update after admission, which may differ under \texttt{mask}. Following conflict resolution, the installer checks the declared edit limits on the fraction of modified entries and the relative Frobenius-norm change of each tensor with respect to the current parent state. Only admitted updates contribute to materialization and ownership; rejected requests are recorded separately without altering the accepted state (Fig.~\ref{fig:overview}(b)).


\subsection{Uninstallation by Deterministic Prefix Replay}
Given an accepted log $\Log=(r_1,\ldots,r_n)$, the fresh-installation reference $s^\star_{-k}$ is obtained by submitting $(P_1,\ldots,P_{k-1},P_{k+1},\ldots,P_n)$ to an empty instance under identical execution conditions. Historically rejected requests are excluded, although previously admitted programs may be rejected during replay.

\begin{algorithm}[!t]
\caption{\texttt{uninstall}: Deterministic prefix replay}
\label{alg:uninstall}
\begin{algorithmic}[1]
\REQUIRE Log $\Log$, base $\theta_0$, policy $\pi$, removal index $k$
\ENSURE State equivalent to $s^\star_{-k}$
\STATE $\Log_{\rm saved}\leftarrow\Log$;\quad $O\leftarrow\emptyset$
\STATE $S\leftarrow(P_{k+1},\ldots,P_n)$; \quad $\Log\leftarrow(r_1,\ldots,r_{k-1})$
\STATE Reconstruct ownership from $\Log$
\FOR{each $P$ in $S$, in order}
    \STATE $\theta\leftarrow\theta(\Log)$;\quad $E\leftarrow\mathcal E_P(\theta)$
    \STATE $\widehat{\Delta}\leftarrow P(\theta,E)$
    \STATE $(\Delta,U,o)\leftarrow\textsc{Admit}_\pi(\widehat{\Delta},\Log)$
    \IF{$o=\textsc{installed}$}
        \STATE Append $(P,\Delta,U)$ to $\Log$
        \STATE Update ownership using $P$ and $U$
    \ENDIF
    \STATE Append $o$ to $O$
\ENDFOR
\STATE \textbf{on exception:} restore $\Log_{\rm saved}$; ownership map; re-raise
\RETURN $\Log,O$
\end{algorithmic}
\end{algorithm}


Algorithm~\ref{alg:uninstall} restores the preceding prefix, discards all stale suffix updates, and sequentially reinstalls surviving programs using the ordinary installer. Rejections leave the accepted state unchanged, whereas unexpected exceptions restore the saved state, ensuring atomicity of the in-memory accepted state.


\begin{theorem}[Exactness of prefix replay]
\label{thm:replay}
Fix the base $\theta_0$ and its allocation, the program versions, the evidence rule $\mathcal E$, the policy $\pi$, and the numerical environment, and suppose that every installer transition is deterministic. For any valid history and any accepted index $k$, Algorithm~\ref{alg:uninstall} returns a state with the same materialized parameter bytes, the same ownership map, and the same suffix outcomes as the fresh-installation reference $s^\star_{-k}$.
\end{theorem}

\begin{proof}
A fresh run on $P_1,\ldots,P_{k-1}$ observes the same inputs as the original run and therefore reproduces the records $r_1,\ldots,r_{k-1}$; by Proposition~\ref{prop:log}, the restored prefix materializes to identical bytes. As the induction hypothesis, assume that the replayed and the fresh machine hold equal states before a surviving request $P$. Both serve the same $\theta$ and the same evidence $\mathcal E_P(\theta)$ to the same deterministic program, and both apply the same policy to the same proposal against the same ownership map. Hence, they obtain the same effective update, unit assignment, and outcome. If the outcome is \textsc{installed}, both append the same record; otherwise, both keep their (equal) states. Induction over the suffix and the fixed summation order in \eqref{eq:state} complete the proof.
\end{proof}



\begin{remark}[Replay order]
Retaining stale suffix updates during replay exposes programs to future states, whereas independently replaying programs against the restored prefix neglects their sequential dependencies. Both violate the state-equality invariant of Theorem~\ref{thm:replay}, motivating the independent verification in Section~\ref{sec:exact}. Histories involving intermediate growth additionally require reproduction of the allocation history or proof of replay equivalence.
\end{remark}

\emph{Complexity.} Removing the request at position $k$ of $n$ executes at most $n-k$ programs; removing the most recent request executes none. The log stores one float64 array per changed tensor per program. Section~\ref{sec:cost} reports measured time and storage.

\subsection{Illustrative Example of Policy-Dependent Replay}

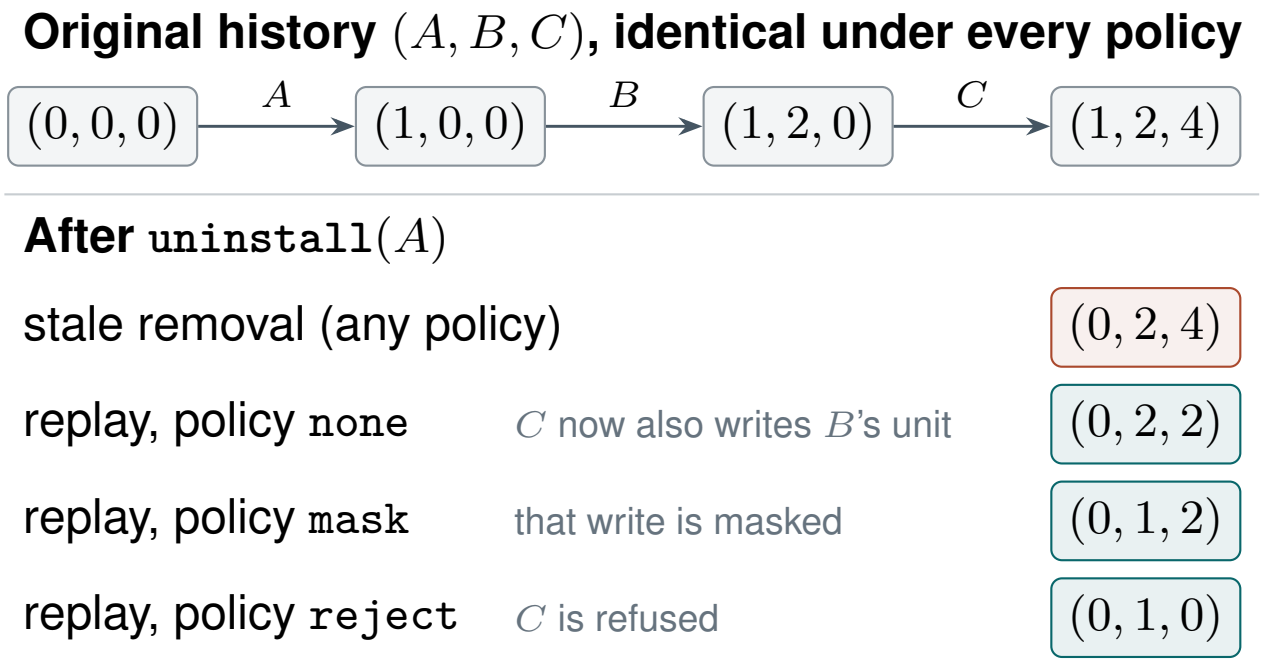
\begin{figure}[!t]
\centering
\begin{tikzpicture}[x=1cm,y=1cm,font=\footnotesize\sffamily,
 st/.style={draw=ink!55,rounded corners=2pt,fill=papergray,minimum height=.52cm,minimum width=1.25cm,inner sep=1.5pt},
 go/.style={-{Stealth[length=1.6mm]},draw=ink!85,line width=.55pt}]
\node[anchor=west,font=\footnotesize\sffamily\bfseries] at (-.2,2.55) {Original history $(A,B,C)$, identical under every policy};
\node[st] (s0) at (.45,1.95) {$(0,0,0)$}; \node[st] (s1) at (2.75,1.95) {$(1,0,0)$};
\node[st] (s2) at (5.05,1.95) {$(1,2,0)$}; \node[st] (s3) at (7.35,1.95) {$(1,2,4)$};
\draw[go] (s0)--node[above,font=\scriptsize]{$A$}(s1); \draw[go] (s1)--node[above,font=\scriptsize]{$B$}(s2); \draw[go] (s2)--node[above,font=\scriptsize]{$C$}(s3);
\draw[ink!25] (-.2,1.5)--(8.1,1.5);
\node[anchor=west,font=\footnotesize\sffamily\bfseries] at (-.2,1.2) {After \texttt{uninstall}$(A)$};
\node[anchor=west] at (-.2,.62) {stale removal (any policy)}; \node[st,draw=rust,fill=rust!8] at (7.35,.62) {$(0,2,4)$};
\node[anchor=west] at (-.2,-.02) {replay, policy \texttt{none}}; \node[st,draw=teal,fill=teal!9] at (7.35,-.02) {$(0,2,2)$};
\node[anchor=west] at (-.2,-.66) {replay, policy \texttt{mask}}; \node[st,draw=teal,fill=teal!9] at (7.35,-.66) {$(0,1,2)$};
\node[anchor=west] at (-.2,-1.30) {replay, policy \texttt{reject}}; \node[st,draw=teal,fill=teal!9] at (7.35,-1.30) {$(0,1,0)$};
\node[anchor=west,text=ink!70,font=\scriptsize\sffamily] at (3.05,-.02) {$C$ now also writes $B$'s unit};
\node[anchor=west,text=ink!70,font=\scriptsize\sffamily] at (3.05,-.66) {that write is masked};
\node[anchor=west,text=ink!70,font=\scriptsize\sffamily] at (3.05,-1.30) {$C$ is refused};
\end{tikzpicture}
\caption{A three-weight machine in which every decision can be checked by hand. $A$ adds 1 to $x_1$; $B$ adds $1+\sum_i x_i$ to $x_2$; $C$ adds $1+\sum_i x_i$ to $x_3$ and, \emph{only if} $x_1=0$, also adds 1 to $x_2$. Each weight is one ownable unit. Removing $A$ changes what $B$ writes, what $C$ writes, \emph{where} $C$ writes, and, depending on the protection policy, whether $C$ is admitted at all. Stale removal matches none of the three correct answers.}
\label{fig:toy}
\end{figure}

Fig.~\ref{fig:toy} illustrates the smallest machine on which all three failure modes are visible. After $A$ is removed, program $B$ reads a smaller sum and writes 1 instead of 2. Program $C$ then also reads a smaller sum, so its conditional branch fires and it additionally proposes a write to the unit that $B$ now owns. Although the three original histories ended with identical parameters, the three policies yield different correct answers: $(0,2,2)$ under \texttt{none}, $(0,1,2)$ under \texttt{mask}, and $(0,1,0)$ under \texttt{reject}. Stale removal returns $(0,2,4)$ in all cases. These intermediate states are verified against analytical values in our regression suite.

\subsection{Conditions for Reusing a Recorded Update}

Replaying every successor is conservative. The following proposition gives a sufficient condition under which a recorded proposal can be retained.

\begin{proposition}[Sufficient condition for proposal reuse]
\label{prop:reuse}
If a program and all its observable inputs, including accessed parameters, evidence, and forward-pass inputs, remain unchanged, its original proposal $\widehat{\Delta}$ may be reused, provided that admission is reapplied to the current state. Reuse at any suffix position satisfying this condition is equivalent to re-execution.
\end{proposition}

\begin{proof}
Identical inputs yield identical proposals. Reapplying admission therefore preserves state equality by the inductive argument of Theorem~\ref{thm:replay}.
\end{proof}

Reuse requires the original proposal rather than the admitted update, since previously masked modifications may become admissible after removal. Thus, the accepted-update log alone is insufficient for general reuse of proposals. Moreover, the condition concerns a program's read set, not its write set. Disjoint write sets do not guarantee computational independence, particularly when unit selection involves network-wide forward passes (Section~\ref{sec:cost}).

\subsection{Closed-Form Stale Error for Linear Editors}
\label{sec:laws}
For an important class of programs, the stale error in \eqref{eq:stale-error} admits a closed-form expression. Let $H=\Delta_A|_W$ denote the removed update. The following results assume exact arithmetic, an unchanged computational branch and linear operator before and after removal, and admission that preserves the stated linearity.

\begin{proposition}[Trace law]
\label{prop:trace}
If the surviving editor satisfies $d_B(W)=\mathsf L_B W$ for a fixed linear operator $\mathsf L_B$, then, for parent tensors differing only by $H$,
\begin{equation}
    h_B=\mathsf L_B H.
\end{equation}
The stale model therefore retains the image of the removed change under the survivor's own operator, independently of the base weights.
\end{proposition}

\begin{proof}
By linearity, $h_B=d_B(W+H)-d_B(W)=\mathsf L_B H$.
\end{proof}

Thus, stale removal is error-free for the surviving edit if and only if $H\in\ker(\mathsf L_B)$. Consider a contrast editor that amplifies spatial variations within each input filter. Let $P$ denote the mean-centering operator on each $h\times w$ kernel slice:
\begin{equation}
    (PW)_{ocuv}=W_{ocuv}-\frac{1}{hw}\sum_{i=1}^{h}\sum_{j=1}^{w}W_{ocij},
    \label{eq:center}
\end{equation}
with update $d_B(W)=(\gamma-1)PW$, where $\gamma>1$. Proposition~\ref{prop:trace} gives
\begin{equation}
    h_B=(\gamma-1)PH.
    \label{eq:trace}
\end{equation}
Hence, the stale error vanishes if and only if $H$ is spatially constant within each kernel slice.

\begin{corollary}[Amplification law]
\label{cor:amp}
Let the removed contrast update be $H=(\gamma-1)PW_0$ and the surviving editor satisfy $d_B(W)=\mathsf L_B PW$. Then,
\begin{equation}
    d_B(W_0+H)=\gamma d_B(W_0).
    \label{eq:amp}
\end{equation}
\end{corollary}

\begin{proof}
Since $P^2=P$, we obtain $P(W_0+H)=PW_0+(\gamma-1)PW_0=\gamma PW_0$. The result follows from the linearity of $\mathsf L_B$.
\end{proof}



Equation~\eqref{eq:amp} means that after the contrast program is ``removed,'' the surviving denoising edit is applied at $\gamma$ times its intended strength. The removed program's own update is gone, but its gain persists in its successor. Both laws make quantitative predictions from quantities available \emph{before} the successor is rerun, and Section~\ref{sec:mechanism} tests them against archived updates.

\section{Experimental Design}
\label{sec:setup}

\subsection{Networks, Tasks, and Programs}

\emph{Networks:} The primary network is a ViT-Lite-7/4 classifier \cite{cct} trained on CIFAR-10, comprising a $4\times4$ convolutional stem with 256 filters and seven transformer blocks, each with 512 MLP hidden units (3{,}584 ownable units). Experiments use checkpoints with training seeds 100--104. The second architecture is a ResNet-20 \cite{resnet} with seed 100 and 16 $3\times3$ input filters.

\emph{Tasks:} Programs target two CIFAR-10-C corruptions at severity five \cite{cifarc}: Gaussian noise (standard deviation 0.10) and low contrast (channel-centered scaling by 0.15), illustrated in Fig.~\ref{fig:images}. On the 10{,}000 official test images, the unedited seed-100 ViT-Lite achieves 34.68\% and 58.80\% accuracy under noise and contrast, respectively, compared with 23.71\% and 24.77\% for ResNet-20.

\emph{Programs:} We execute 14 programs generated by a language model for the ViT-Lite without modification: nine targeting noise (\pname{N1}--\pname{N9}) and five targeting contrast (\pname{C1}--\pname{C5}). Table~\ref{tab:programs} summarizes their computational dependencies, modification scope, and standalone accuracy gains. The programs span gated MLP corrections, stem filtering, and centered kernel rescaling. Two are data-free, one uses a fixed clean replay set, and eleven receive model-dependent evidence. Each improves its target accuracy when installed alone. Execution uses the WeightCode sandbox with a virtual clock, no network access, and a 300-second budget. Archived session identifiers are provided in the supplementary material.

\begin{table}[!t]
\centering\footnotesize
\caption{Program cohort: Units and entries denote modified MLP units and parameter entries on ViT-Lite. Gains are standalone target-accuracy improvements (pp) on ViT-Lite and ResNet-20, measured on the test set ($^\dagger$4{,}000-image development set). ``--'' denotes an empty ResNet-20 edit.}
\label{tab:programs}
\setlength{\tabcolsep}{3pt}
\begin{tabular}{@{}llrrrr@{}}
\toprule
 & Writes (ViT-Lite) & Units & Entries & \multicolumn{2}{c}{Gain} \\
 & & & & ViT & ResNet \\
\midrule
\pname{N1} & MLP units, output biases & 6 & 3{,}846 & 31.6$^\dagger$ & -- \\
\pname{N2} & MLP units (4 blocks) & 8 & 4{,}104 & 30.3$^\dagger$ & -- \\
\pname{N3} & stem, MLP units & 12 & 19{,}724 & 33.7$^\dagger$ & -- \\
\pname{N4}$^{\rm c}$ & stem, MLP outputs (5 blocks) & 80 & 34{,}304 & 18.5 & 2.9 \\
\pname{N5}$^{\rm n}$ & stem, MLP units & 32 & 24{,}848 & 15.1$^\dagger$ & -- \\
\pname{N6} & stem, norm scales & 0 & 13{,}056 & 12.6 & 20.6 \\
\pname{N7} & stem & 0 & 12{,}544 & 4.6 & 5.1 \\
\pname{N8} & stem & 0 & 12{,}544 & 10.3 & 19.4 \\
\pname{N9}$^{\rm n}$ & stem, head bias & 0 & 12{,}298 & 9.5 & 6.9 \\
\midrule
\pname{C1} & stem, gated units (block 2) & 8 & 16{,}648 & 17.5 & -- \\
\pname{C2} & MLP units (adaptive) & 22 & 11{,}798 & 11.5$^\dagger$ & -- \\
\pname{C3} & stem, embeddings, attention & 8 & 97{,}792 & 9.5 & 8.0 \\
\pname{C4} & stem: $(\gamma-1)PW$ & 0 & 12{,}288 & 9.8 & 13.8 \\
\pname{C5} & stem, embeddings, attention & 0 & 112{,}640 & 11.4 & 10.7 \\
\bottomrule
\multicolumn{6}{@{}l}{\scriptsize $^{\rm n}$ Data-free.\quad $^{\rm c}$ Fixed clean replay set.}
\end{tabular}
\end{table}

\subsection{Studies}

Table~\ref{tab:design} summarizes five complementary studies.

\emph{S1: Lifecycle.} A script of nine installation and uninstallation requests, followed by removal of all remaining programs, is executed under six configurations varying growth (0 or 96 units per block), removal method (drop or replay), and protection (\texttt{none}, \texttt{mask}, or \texttt{reject}). After \emph{every} removal, a second machine is built from scratch, the surviving requests are installed on it in order, and the two machines are compared.

\emph{S2: Pair screen.} All $9\times5\times2=90$ ordered noise--contrast pairs $(A,B)$ are installed on seed-100 ViT-Lite. Stale removal of $A$ is compared with standalone installation of $B$ using 12{,}000 development predictions (4{,}000 images per clean, noise, and contrast condition). Both parent weights and model-dependent evidence may vary between installations.

\emph{S3: Evidence controls.} To isolate weight- and evidence-induced effects, we (i) execute each of the 11 evidence-dependent programs twice on the unchanged base with different evidence draws and (ii) vary parent weights while fixing the survivor's complete evidence, including stored predictions. Fixed-evidence removal is evaluated for \pname{N2} (five predecessors, development set) and \pname{C1} (nine predecessors, test set).

\emph{S4: Seed replication.} The 14 fixed-evidence histories from S3 are repeated on four additional ViT-Lite checkpoints using base-specific evidence. Histories, survivors, and the 10-pp severity threshold are fixed before scoring.

\emph{S5: Matched architectures.} The eight programs producing non-empty ResNet-20 edits define 30 ordered noise--contrast histories, evaluated on both seed-100 architectures using identical program files and test images. Stale removal and \texttt{uninstall} are compared against the independent, standalone installation of the survivor. Program eligibility is determined by a prior standalone audit.

In S3--S5, all candidate updates are frozen and hashed before held-out evaluation, and test images are checked for exact duplicates against the training and development sets. S2--S5 use no growth and policy \texttt{none}, corresponding to unrestricted in-place editing.

\begin{table}[!t]
\centering\footnotesize
\caption{Experimental studies and evaluation objectives.}
\label{tab:design}
\setlength{\tabcolsep}{3pt}
\begin{tabular}{@{}lllp{3.25cm}@{}}
\toprule
 & Variable & Histories & Objective \\
\midrule
S1 & Runtime configuration & 35 removals & State and decision exactness \\
S2 & Ordered pairs & 90 & Behavioral effects of stale removal \\
S3 & Evidence, weights & 11; 5+9 & Isolation of evidence and weight effects \\
S4 & Training seed & 56 & Recurrence of severe losses \\
S5 & Architecture & 60 & Cross-architecture exactness and effects \\
\bottomrule
\end{tabular}
\end{table}

\subsection{Statistical Treatment}

Because histories share programs, bases, and images, we report counts as descriptions of the evaluated panels rather than population rates. Confidence intervals for accuracy gaps are computed from paired per-image differences. For the nine \pname{C1} histories, differences are averaged across histories within each image before interval estimation, preserving dependencies induced by shared reference predictions and labels. Post hoc analyses are identified as retrospective.

\section{Results}
\label{sec:results}

\subsection{Exactness of Uninstallation}
\label{sec:exact}
\begin{figure}[!t]
\centering
\includegraphics[width=\textwidth]{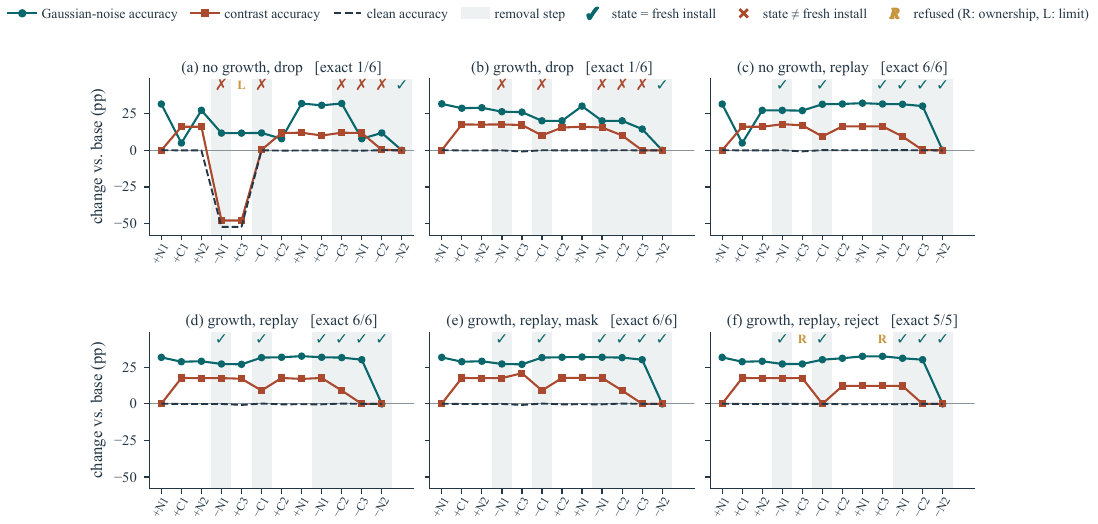}
\caption{Lifecycle under six runtime configurations (S1, seed-100 ViT-Lite, development set). Curves indicate changes in accuracy relative to the base ($+$: install; $-$: uninstall). Without replay (a, b), only the final empty state matches the fresh-installation reference. Replay (c)--(f) ensures exactness irrespective of growth and protection policy. Growth alone (b) conceals incorrect states from accuracy monitoring.}
\label{fig:lifecycle}
\end{figure}

We evaluate uninstallation exactness through a multi-program lifecycle (S1) and 60 two-program removal histories across two architectures (S5). Fig.~\ref{fig:lifecycle} presents the lifecycle results under six runtime configurations, with markers indicating whether each removal reproduces the independently constructed reference state. Detailed per-configuration results, replay times, and log sizes are reported in Table~\ref{tab:cost}, and numerical residue from in-place undo is reported in Table~\ref{tab:uninstall} of the supplementary material. Cross-architecture results are summarized in Table~\ref{tab:matched}.

\emph{Numerical residue:} Installing each of the 14 programs alone on the seed-100 ViT-Lite and subtracting its update in float32 failed to restore the base in 13 of 14 cases. A median of 2{,}034 parameters (10\% of those changed by the program) differed from their original values, with a maximum deviation of $1.2\times10^{-6}$. Although none of the 12{,}000 monitored predictions changed, parameter hashes differed (so this failure is behaviorally invisible). Log-based materialization restored the base bitwise in all 14 cases, confirming Proposition~\ref{prop:log}.

\emph{Exactness of replay:} Fig.~\ref{fig:lifecycle} presents the lifecycle experiment (S1), comprising the sequence $+\pname{N1}$, $+\pname{C1}$, $+\pname{N2}$, $-\pname{N1}$, $+\pname{C3}$, $-\pname{C1}$, $+\pname{C2}$, $+\pname{N1}$, and $+\pname{C3}$, followed by removal of all remaining programs in reverse order. Across four replay configurations, \textbf{23 of 23} removals reproduced the independently constructed reference in parameter bytes, ownership, memory map, and suffix admission outcomes. Under each of the two drop policies, only the final empty state (1 of 6 removals) matched -- the final one, after which the log is empty. Hence, an evaluation that inspects only the end state of a lifecycle would therefore accept both faulty policies.

\emph{Accuracy versus state exactness:} Consider the first removal (step 4), dropping \pname{N1} without growth reduced clean and contrast accuracy by 52.35 and 47.95 pp relative to the base, respectively, changing 2{,}473 of 4{,}000 clean predictions. Here, \pname{C1} had overwritten two units of \pname{N1}. With 96 additional units per block, clean accuracy remained within 0.05 pp of the base, and replay and drop differed by less than 1 pp across monitored conditions. Nevertheless, five of six dropped states were incorrect, and the noise-accuracy gain at step 11 was 14.5 pp compared with 30.2 pp for replay. Thus, growth can mitigate accuracy degradation but does not ensure state exactness.

\emph{Effect on subsequent admission:} Step 5 requests \pname{C3} but was rejected on the ungrown, dropped state because its update exceeded relative-change limits in three blocks, whereas replay admitted it. Under \texttt{reject}, \pname{C3} was legitimately refused for targeting eight owned units, and the subsequent removal correctly replays one successor instead of two. Incorrect removal therefore affects subsequent admission decisions as well as parameter states.

Across the two architectures in S5, \texttt{uninstall} reproduced the fresh-installation reference in all \textbf{60 histories}, whereas stale removal altered the parameters in every history.

\subsection{Behavioral Effects of Stale Removal}
\label{sec:behavior}

\begin{figure}[!t]
\centering
\includegraphics[width=\textwidth]{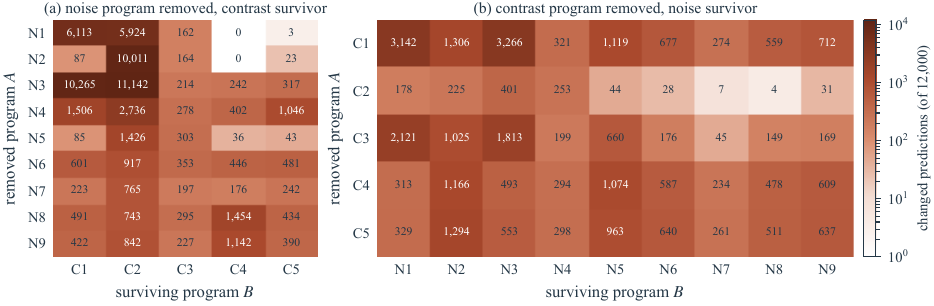}
\caption{Prediction disagreements between stale removal of $A$ and standalone installation of $B$ across 90 ordered pairs (S2, 12{,}000 development predictions per pair). Only two histories exhibit no disagreement.}
\label{fig:pairs}
\end{figure}

\emph{Prevalence of behavioral changes:} Across the 90 ordered pairs in S2 (Fig.~\ref{fig:pairs}), stale removal changed predictions in \textbf{88 of 90} histories. The relative update discrepancy, defined as $\|\Delta_B^{\rm stale}-\Delta_B^{\rm fresh}\|_F/\|\Delta_B^{\rm fresh}\|_F$, had a median of 0.50 and a maximum of 2.9, indicating that predecessor removal can alter a successor's update by several times its original magnitude. The two unaffected histories involve survivor \pname{C4}, which accesses only the stem, following \pname{N1} or \pname{N2}, neither of which modifies it. These cases satisfy Proposition~\ref{prop:reuse}. Conversely, removing \pname{N8} before \pname{C4} changes 1{,}454 predictions.

\emph{Weight versus evidence dependence:} In S3, the evidence shown to $B$ is regenerated on the edited parent, so its examples can change together with the weights. Three observations distinguish weight-induced effects from evidence sampling (S3). First, survivors without sampled evidence (\pname{N5}, \pname{N9}, and \pname{N4}) changed predictions in all 15 histories. Second, evidence redraws on the unchanged base changed a median of 15 predictions, compared with 478 under stale removal for the same programs. This difference favored greater sensitivity to stale removal in 10 of 11 programs; the exception, \pname{N7}, produced an empty update for one draw. Third, with complete evidence fixed, fresh \pname{N2} achieved 65.80\% noise accuracy, outperforming its stale counterparts after all five contrast predecessors by 1.30--16.43 pp (mean 10.95 pp), while clean-accuracy changes remained within 0.08 pp.

\begin{figure}[!t]
\centering
\includegraphics[width=0.53\textwidth]{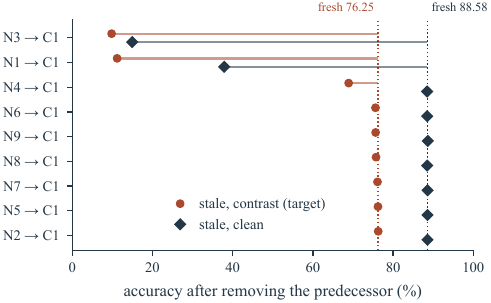}
\caption{Fixed-evidence removal of nine noise predecessors of \pname{C1} (S3, seed-100 ViT-Lite, 10{,}000 test images). Dotted lines and markers denote fresh and stale accuracies, respectively.}
\label{fig:c1}
\end{figure}

\emph{Concentration of severe losses:} Fig.~\ref{fig:c1} shows the nine fixed-evidence histories of survivor \pname{C1} on the test set. Fresh \pname{C1} achieves 76.25\% contrast and 88.58\% clean accuracy. Following removal of \pname{N1} and \pname{N3}, stale contrast accuracy falls to 11.19\% and 9.82\%, and clean accuracy to 37.89\% and 14.94\%, respectively. Removing \pname{N4} reduces contrast accuracy by 7.33 pp but clean accuracy by only 0.10 pp. The remaining six histories exhibit gaps of less than 1 pp. The mean target-accuracy gap is \textbf{15.63 pp} (95\% CI: 15.33--15.94), compared with a median of 0.61 pp, indicating that severe losses are concentrated in a small subset of histories.

\subsection{Consistency Across Trained Bases}
\label{sec:seeds}

\begin{figure}[!t]
\centering
\includegraphics[width=0.52\textwidth]{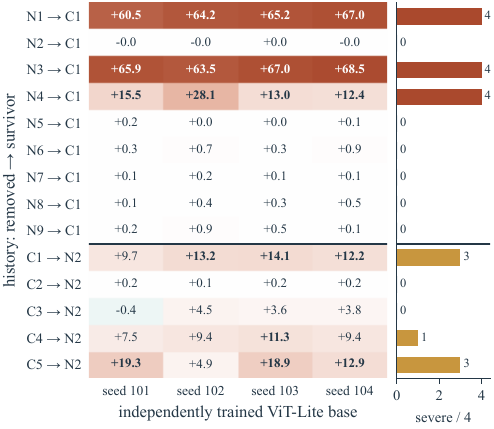}
\caption{Accuracy gaps $g$ (fresh minus stale, pp) for 14 fixed-evidence histories across four additional ViT-Lite bases (S4, 10{,}000 test images). Bold entries indicate severe losses ($g\ge10$).}
\label{fig:seeds}
\end{figure}

A failure on one checkpoint could be an accident of that checkpoint. Study S4 therefore repeats the 14 histories of survivors \pname{C1} and \pname{N2} on four independently trained bases (Fig.~\ref{fig:seeds}). We write $A\to B$ for the history in which $A$ is removed and $B$ survives. All 56 histories were evaluable, and \textbf{19 of 56} crossed the prespecified 10-pp threshold: 4, 4, 6, and 5 on the four seeds. The histories \pname{N1}$\to$\pname{C1}, \pname{N3}$\to$\pname{C1}, and \pname{N4}$\to$\pname{C1} exhibit losses of 60.5--67.0, 63.5--68.5, and 12.5--28.1 pp, respectively, across all four bases. The remaining six \pname{C1} histories never exceed 0.9 pp, with \pname{N2}$\to$\pname{C1} remaining within 0.03 pp. For survivor \pname{N2}, two histories are severe on three bases, but none on all four; \pname{C5}$\to$\pname{N2} ranges from 4.9 to 19.3 pp.

Overall, three program pairs account for 12 of the 19 severe losses, whereas eight pairs never cross the threshold. This concentration indicates that failure severity depends on the specific predecessor--survivor interaction rather than the survivor alone. Threshold sensitivity analysis yields 23 severe cases at 5 pp and eight at 50 pp, with the latter corresponding exclusively to \pname{N1}/\pname{N3}$\to$\pname{C1} (See supplementary material).

\subsection{Cross-Architecture Evaluation}
\label{sec:arch}
\begin{figure}[!t]
\centering
\includegraphics[width=\textwidth]{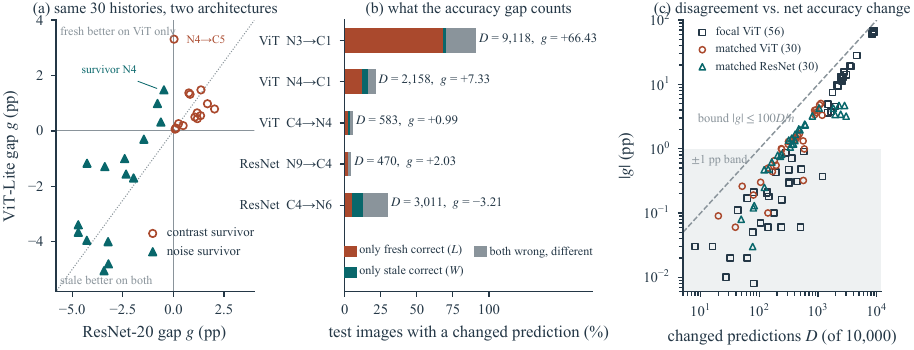}
\caption{(a) Accuracy gaps for 30 matched histories on ResNet-20 and ViT-Lite (S5). (b) Decomposition of prediction disagreements for five representative histories. (c) Relationship between accuracy gap $g$ and prediction disagreement $D$ across 116 fixed-evidence test histories in S4 and S5. The bound $|g|\le100D/n$ is nearly tight for catastrophic failures but substantially looser elsewhere.}
\label{fig:matched}
\end{figure}

Study S5 contains the program files, the test images, and the fixed removal request, and changes only the network. Table~\ref{tab:matched} summarizes the outcome, and Fig.~\ref{fig:matched}(a) plots each history.

\begin{table}[!t]
\centering\footnotesize
\caption{Matched removal histories across two architectures (S5).}
\label{tab:matched}
\setlength{\tabcolsep}{4pt}
\begin{tabular}{@{}lrr@{}}
\toprule
 & ResNet-20 & ViT-Lite \\
\midrule
Replay equals fresh & 30/30 & 30/30 \\
Stale weights differ & 30/30 & 30/30 \\
Stale predictions differ & 30/30 & 30/30 \\
Severe loss ($g\ge10$ pp) & 0/30 & 0/30 \\
Fresh / stale better & 15 / 15 & 18 / 12 \\
Range of $g$ (pp) & $[-4.70,2.03]$ & $[-5.05,3.31]$ \\
Median $g$, contrast (pp) & $+0.82$ & $+0.55$ \\
Median $g$, noise (pp) & $-3.21$ & $-1.56$ \\
Median $D$ & 370 & 358 \\
Range of $D$ & 49--3{,}011 & 20--1{,}174 \\
$|g|\le1$ / also $D\ge100$ & 11 / 7 & 14 / 10 \\
\bottomrule
\end{tabular}
\end{table}

\emph{Exactness and severity:} Replay is exact in all 60 histories, whereas stale removal changes both parameters and predictions in every history (see Table~\ref{tab:matched} and Fig.~\ref{fig:matched}(a)). Neither architecture exhibits severe losses. However, this panel excludes \pname{C1} and \pname{N2}, which produce empty ResNet-20 edits. The difference between S4 (19/56 severe losses) and S5 (0/60) therefore cannot be attributed to architecture alone.

\emph{Direction of accuracy changes:} All 15 contrast-survivor histories favor the fresh model on both architectures. Conversely, stale models outperform fresh models in all 15 noise-survivor histories on ResNet-20 and 12 on ViT-Lite, by up to 5.05 pp. The three exceptions involve survivor \pname{N4}. Accuracy-based model selection may therefore favor stale edits despite their departure from the intended reference state. Section~\ref{sec:mechanism} shows that this regularity has an exact underlying algebraic mechanism.

\begin{figure}[!t]
\centering
\includegraphics[width=0.58\textwidth]{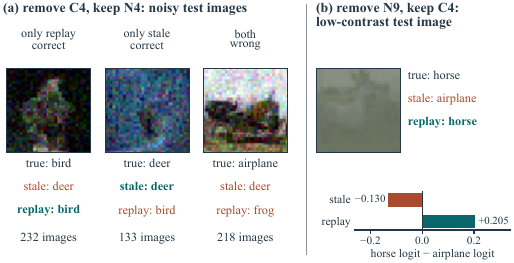}
\caption{Prediction disagreements between stale removal and replay on seed-100 ViT-Lite. (a) \pname{C4}$\to$\pname{N4}: 583 disagreements despite a 0.99-pp accuracy gap. (b) \pname{N9}$\to$\pname{C4}: a prediction flip induced solely by differences in the patch-projection kernel.}
\label{fig:images}
\end{figure}

\emph{Limitations of accuracy-based verification:} Fig.~\ref{fig:matched}(b) decomposes prediction disagreements for five histories. For the catastrophic \pname{N3}$\to$\pname{C1} history, fresh-only correct predictions dominate ($L=6{,}817$, $W=174$), and $g$ closely tracks $D$. Conversely, ResNet-20 \pname{C4}$\to$\pname{N6} yields 3{,}011 disagreements ($L=487$, $W=808$, and 1{,}716 distinct incorrect predictions) but an accuracy gap of only $-3.21$ pp. ViT-Lite \pname{C4}$\to$\pname{N4} similarly changes 583 predictions for a gap of $+0.99$ pp (Fig.~\ref{fig:images}(a)). In \pname{N9}$\to$\pname{C4}, differences confined to the patch-projection kernel reverse the horse--airplane logit margin from $-0.130$ to $+0.205$ (Fig.~\ref{fig:images}(b)).

A retrospective $\pm1$-pp acceptance criterion would accept 25 matched histories, although 17 change at least 100 of 10{,}000 predictions. Across the 116 test histories in S4 and S5 (Fig.~\ref{fig:matched}(c)), 54 satisfy this tolerance, of which 36 change at least 100 predictions. The median ratio of $|g|$ to its upper bound $100D/n$ is 0.33. These results demonstrate that aggregate accuracy can conceal substantial behavioral changes, motivating the joint reporting of $L$, $W$, and $D$.
\section{Mechanistic Analysis of Stale Updates}
\label{sec:mechanism}

Using updates frozen before evaluation, we retrospectively investigate how stale updates retain influence from removed programs without further model execution.

\subsection{Empirical Validation of the Trace and Amplification Laws}

\begin{figure}[!t]
\centering
\includegraphics[width=\textwidth]{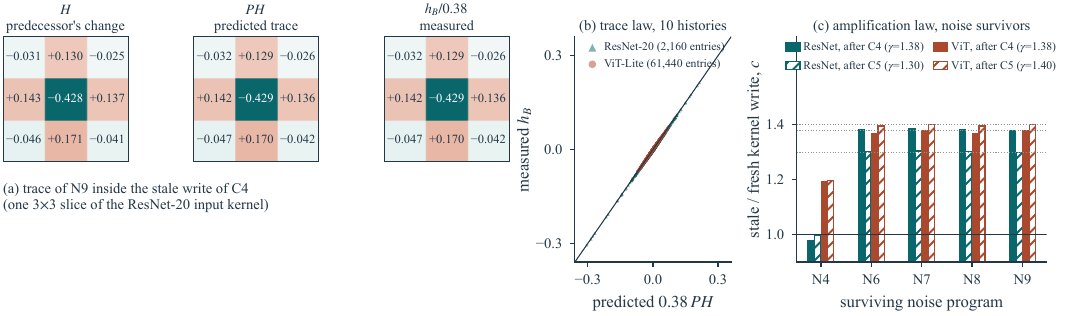}
\caption{Validation of the trace and amplification laws using frozen updates from S5. (a) Removed kernel update $H$, its centered component $PH$, and the measured stale error normalized by $\gamma-1$. (b) Predicted versus measured stale errors across ten \pname{C4} histories. (c) Least-squares scaling factor $c$ between stale and fresh kernel updates, with dotted lines indicating the theoretical gains $\gamma$.}
\label{fig:linear}
\end{figure}

\emph{Trace law:} Program \pname{C4} amplifies spatial kernel variations through $d(W)=(\gamma-1)PW$, with gain capped at $\gamma=1.38$. Although its evidence-dependent gain and forward-pass guard may change with the parent, equation~\eqref{eq:trace} predicts that, if the same branch is taken, the stale error is $0.38 PH$, a quantity computable from the removed program's update alone. We compared this prediction with the measured difference between the stale and the fresh update of \pname{C4} for its five noise predecessors on each architecture (Fig.~\ref{fig:linear}(a) and (b)). Across its ten histories in S5, the measured errors range from 8\% to 49\% of the fresh-update norm and agree with the prediction to a relative residual below $1.1\times10^{-15}$ when $H$ is computed from the served float32 parameters (Fig.~\ref{fig:linear}(a), (b)). Using the logged float64 update instead increases the residual to at most $3.2\times10^{-7}$, reflecting the propagation of parent-state rounding through the successor.

The law also holds for \pname{C5} on ResNet-20 ($\gamma=1.30$, five histories), with residuals below $3.2\times10^{-7}$ using logged updates. On ViT-Lite, where \pname{C5} also edits the first attention layer, the law holds for its stem update with $\gamma=1.40$ to within 0.6\% for four predecessors but deviates after \pname{N4}, corresponding to the largest accuracy loss (3.31 pp) in the matched ViT-Lite panel. Fig.~\ref{fig:linear}(a) illustrates the retained influence: although \pname{N9} is removed, the stale update of \pname{C4} retains 38\% of its spatially centered kernel modification, as predicted by the trace law.

\emph{Amplification law.} Corollary~\ref{cor:amp} predicts that removing a contrast editor leaves a homogeneous noise editor with $\gamma$ times its fresh update. For \pname{N6}--\pname{N9}, the fitted scaling factor $c$ ranges from 1.380 to 1.385 after \pname{C4} and from 1.300 to 1.304 after \pname{C5} on ResNet-20, closely matching the respective predictions of 1.38 and 1.30. On ViT-Lite, $c$ ranges from 1.368 to 1.400 (predicted gains: 1.38 and 1.40). The unexplained component accounts for only 0.2--5\% of the stale error (Fig.~\ref{fig:linear}(c)). 

In all 16 histories satisfying the amplification law, stale models outperform fresh models by 1.6--5.1 pp, suggesting that stronger denoising benefits severity-five noise. Conversely, \pname{N4}, which fits low-rank corrections from clean replay data, is not homogeneous in the kernel ($c\approx1.0$ on ResNet-20 and $1.19$ on ViT-Lite, with residuals exceeding 85\%). It accounts for all three sign reversals on ViT-Lite in Fig.~\ref{fig:matched}(a).

These laws provide a mechanistic interpretation of the systematic accuracy differences in Section~\ref{sec:arch}: stale contrast updates retain transformed noise, whereas stale noise updates retain the amplification induced by the removed contrast editors. Consequently, improved accuracy does not establish that removal is correct. For example, Case~B of Fig.~\ref{fig:cases}, achieving 47.54\% accuracy, retains a kernel update approximately $1.383$ times that of the intended standalone \pname{N6} edit.

\subsection{Localization of Recurring Catastrophic Failures}

\begin{figure}[!t]
\centering
\includegraphics[width=\textwidth]{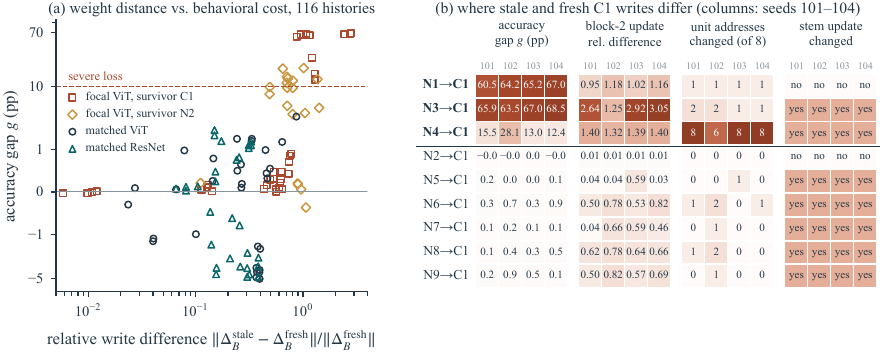}
\caption{(a) Relative update discrepancy versus accuracy gap across the 116 test histories in S4 and S5. (b) Update decomposition for the 36 \pname{C1} histories in S4. Severe losses after \pname{N1} originate in transformer block~2 despite substantial overlap in modified units, whereas \pname{N4} induces greater unit reassignment but smaller losses.}
\label{fig:distance}
\end{figure}

Unlike the linear editors, \pname{C1} modifies the stem, constructs a contrast-sensitive gate from token statistics, selects eight MLP units in block~2, and fits a low-rank correction through them. Fig.~\ref{fig:distance} compares its stale and fresh updates across 36 histories in S4.

After removing \pname{N1}, the stem updates of \pname{C1} are bit-identical, and seven of eight selected units coincide across all four bases. Nevertheless, the relative block-2 update discrepancy ranges from 95--118\%, resulting in accuracy losses of 60--67 pp. Since all parameters outside block~2 are identical, the failure is localized to this block. The seven shared units account for 70--77\% of the squared discrepancy on three bases and 29\% on the fourth. However, individual unit contributions to accuracy degradation cannot be established without targeted interventions.

After removing \pname{N4}, only zero to two unit addresses coincide, yet the losses (12--28 pp) are consistently smaller than after \pname{N1} on every base. Conversely, removing \pname{N2} preserves all eight addresses and the stem update, with an approximately 1\% block-update discrepancy and accuracy gaps of up to 0.03 pp.




\section{Isolation, Capacity, and Cost}
\label{sec:isolation}

While replay ensures exact removal, growth and ownership protection mitigate interference during installation. In this section, we evaluate their effectiveness and the computational cost of replay (see Figs.~\ref{fig:capacity} and~\ref{fig:cost}).

\subsection{Isolation Through Capacity Expansion}

\begin{figure}[!t]
\centering
\includegraphics[width=\textwidth]{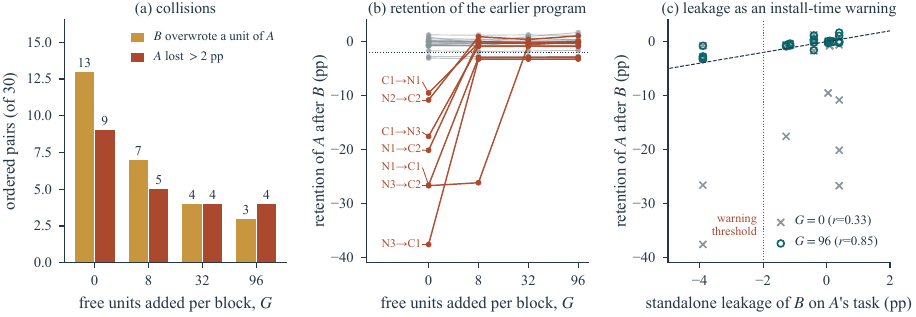}
\caption{Isolation through growth across 30 ordered pairs of unit-writing programs (seed-100 ViT-Lite, development set). (a) Incidence of ownership conflicts and retention losses exceeding 2 pp. (b) Retention across allocation sizes, highlighting pairs with losses exceeding 5 pp. (c) Relationship between retention and standalone leakage. At $G=96$, leakage identifies all four damaging installations.}
\label{fig:capacity}
\end{figure}

We evaluate all 30 ordered noise--contrast pairs $(A,B)$ among the eight unit-writing programs (\pname{N1}--\pname{N5}, \pname{C1}--\pname{C3}) under policy \texttt{none}, with $G\in\{0,8,32,96\}$ free units per block. We define \emph{retention} as the change in $A$'s standalone accuracy gain following installation of $B$.

Without growth, ownership conflicts occur in 13 pairs, with nine losing more than 2 pp (Fig.~\ref{fig:capacity}(a)). \pname{N3} followed by \pname{C1}, $A$ lost 37.6 of its 33.7 pp; that is, it ended below the unedited network. Since many programs favor units with small outgoing weights, zero-initialized units offer alternative locations for modification. At $G=32$, conflicts decrease to four pairs and the maximum loss to 3.2 pp, with no further retention improvement beyond this allocation.

The effectiveness of growth nevertheless depends on program-specific unit selection. For \pname{N3}$\to$\pname{C2}, a 26-pp loss persists until $G=32$. Conversely, \pname{C1} following \pname{N4} consistently modifies four free and four owned units, irrespective of allocation size. Such residual conflicts motivate the \texttt{mask} and \texttt{reject} policies.

\subsection{Residual Interference and Standalone Leakage}

At $G=96$, four pairs retain losses of 2.8--3.2 pp despite three exhibiting no ownership conflicts. All involve incoming program \pname{C1}, which independently degrades noise accuracy. We define \emph{standalone leakage} as the accuracy change induced by $B$ alone on $A$'s target task. Its correlation with retention increases from $r=0.33$ without growth to $r=0.85$ at $G=96$, with a regression slope of 0.68 (Fig.~\ref{fig:capacity}(c)).

Standalone leakage provides a potential cheap installation-time warning -- it can measure leakage per program and warn when it exceeds 2 pp. At $G=96$, the warning flags all five installation leakages, of which four are damaging. However, all four involve \pname{C1}; excluding it yields a mean absolute prediction error of 0.49 pp, compared with 0.45 pp for a zero-change baseline. Further validation is therefore necessary before generalizing this criterion.

Isolation and exact removal address distinct problems (or provide different services): growth and ownership protection constrain the locations of modifications, but neither changes what a later program \emph{reads}. Consequently, growth without replay reproduces the reference in only one of six lifecycle removals (Section~\ref{sec:exact}).

\subsection{Computational Cost and Replay Necessity}
\label{sec:cost}

\begin{figure}[!t]
\centering
\includegraphics[width=0.58\textwidth]{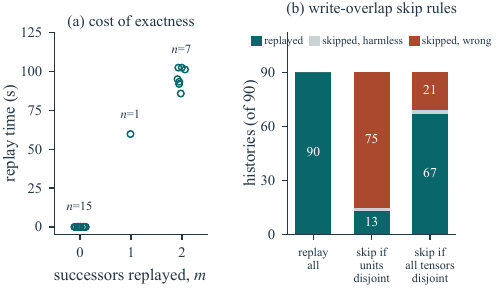}
\caption{(a) Replay time for 23 verified removals in S1, grouped by the number of re-executed successors. (b) Retrospective evaluation of write-overlap-based replay-skipping rules across 90 pairs in S2. Red denotes incorrectly skipped histories with prediction disagreements.}
\label{fig:cost}
\end{figure}

\emph{Complexity:} Let $t_j$ denote the execution time of program $j$ and $s_j$ the number of stored update entries. Installation incurs $O(s_j)$ additional log storage. Removing request $i$ requires prefix reconstruction and at most $n-i$ program executions, with total cost
\begin{equation}
    T_i=T_{\mathrm{mat}}+\sum_{j>i}t_j+T_{\mathrm{adm}},
\end{equation}
where $T_{\mathrm{mat}}$ and $T_{\mathrm{adm}}$ denote the cumulative materialization and admission costs, respectively. Removing the latest request requires no program execution. Logging and replay introduce no additional inference overhead for a fixed allocation.

In S1, log storage never exceeds 25.7~MiB for a network with 3.7 million parameters. Of the 23 verified removals, Fig.~\ref{fig:cost}(a) shows that 15 require no successor execution and incur less than 1~ms of replay time, one requires 59.7~s for a single successor, and seven require two successors (median: 95.1~s; range: 85.8--102.4~s). Total replay time ranges from 162 to 195~s per configuration. Thus, replay cost is dominated by successor execution and increases with suffix length, although longer histories were not evaluated.

\emph{Limitations of selective replay.} A potential strategy to reduce replay costs is to re-execute a successor only when its recorded writes overlap those of the removed program, analogous to dependency tracking in build systems \cite{buildsystems} and shard-local retraining \cite{sisa}. We retrospectively evaluate two replay-skipping rules using recorded write locations from S2 (Fig.~\ref{fig:cost}(b)). Skipping successors with disjoint MLP-unit writes avoids 77 of 90 executions but produces prediction disagreements in 75 cases. Requiring additionally disjoint tensor writes avoids 23 executions but produces disagreements in 21.

Disjoint writes do not establish computational independence because programs may depend on network-wide forward passes, weight statistics, and model-dependent evidence. Exact selective replay requires certifying proposal invariance and reapplying admission to the reconstructed state, consistent with Proposition~\ref{prop:reuse}. Without such guarantees, full suffix replay remains the general mechanism for exact removal.
\section{Discussion}
\label{sec:discussion}

\subsection{Implications of the Findings}

\emph{Reference-based removal verification.} The stale model in Case~B outperforms the requested model by 3.2 pp despite differing on 30\% of test predictions. Similarly, across the 116 histories in S4 and S5, 54 exhibit accuracy gaps within $\pm1$ pp, of which 36 change at least 100 predictions. The trace law further demonstrates that stale updates can retain transformed components of removed edits. Analogous to retraining-based unlearning \cite{thudi2022,xu2023survey}, weight-program removal should therefore be evaluated against the counterfactual state in which the removed request was never installed, rather than through behavioral proxies alone.

\emph{Severity and predictability of stale removal.} Severe losses occur in 19 of 56 seed-replication histories, with two program pairs consistently losing over 60 pp, but are absent from the 60 matched histories. Neither write-location overlap nor changes in unit assignments reliably predict these losses, while update distance requires successor re-execution (Sections~\ref{sec:mechanism} and \ref{sec:cost}). Deterministic replay avoids reliance on such predictive criteria.

\emph{Algebraic removal for linear editors.} The trace law provides a basis for selective replay without program re-execution. Under exact arithmetic, if a survivor satisfies the fixed-operator and linearity assumptions of Proposition~\ref{prop:trace}, its fresh update can be recovered as $\delta_B-d_B(H)$, where $H$ is the difference between its stale and reconstructed parent tensors. Extending this approach to sequential histories requires propagating parent-state changes, reapplying admission, and accounting for finite-precision arithmetic. Implementing such optimizations for programs with certified linearity remains future work.

\subsection{Limitations}

\emph{Experimental scope.} Evaluation is restricted to CIFAR-10 classifiers with at most 3.7 million parameters, 14 programs generated for a single base, two corruptions, and predominantly two-program histories. Reported counts characterize the evaluated panels rather than deployment-level failure rates. Since the two focal survivors produce empty ResNet-20 edits, the architecture dependence of severe failures remains unresolved. Additional exploratory studies are reported in the supplementary material.

\emph{Exactness assumptions.} Theorem~\ref{thm:replay} requires deterministic execution under fixed computational conditions. Programs with uncontrolled randomness, external dependencies, or wall-clock dependence fall outside this guarantee. Furthermore, replay considers only previously admitted requests; historically rejected requests are not reconsidered.

\emph{Scope of removal.} Exact removal concerns the contribution of a program to the parameter state. It provides neither privacy guarantees on the evidence consumed nor protection against malicious effects beyond the reconstructed state \cite{wspbackdoor}.

\section{Conclusion}
\label{sec:conclusion}

Executable weight programs introduce sequential dependencies into neural network maintenance, rendering direct update subtraction insufficient for exact removal. We formalized removal as equivalence to the fresh installation of surviving requests and introduced NeuralOS, which satisfies this specification through deterministic prefix replay. Across two architectures, replay reproduced the independent reference in all 83 evaluated removals, whereas stale removal produced effects ranging from negligible accuracy differences to unintended update amplification and losses exceeding 68 pp. The trace and amplification laws analytically characterize how linear editors retain the influence of programs that have been removed. Future work will investigate dependency-aware selective replay, algebraic removal for certified linear editors, and scalability to larger models and longer installation histories.

\section*{Acknowledgment}
The authors used Claude (Anthropic) to assist with coding, revising the manuscript and supplementary material for grammatical clarity, and preparing the figures. The authors reviewed the content and take responsibility for it.

\bibliographystyle{unsrtnat}
\bibliography{refs}

\clearpage
\setcounter{section}{0}\setcounter{table}{0}\setcounter{figure}{0}
\renewcommand{\thesection}{\Alph{section}}
\renewcommand{\thesubsection}{\thesection.\arabic{subsection}}
\renewcommand{\thetable}{S\arabic{table}}
\renewcommand{\thefigure}{S\arabic{figure}}
\renewcommand{\theHsection}{supp\Alph{section}}
\renewcommand{\theHtable}{S\arabic{table}}
\renewcommand{\theHfigure}{S\arabic{figure}}
\begin{center}{\LARGE\scshape Supplementary Material}\end{center}
\vspace{1ex}
\section{Implementation and Reproducibility}

\subsection{Document Organization}

This supplement adopts the notation and program identifiers of the main text. Section A describes the implementation, data, and reproducibility procedures. Sections B--D provide detailed results for the lifecycle, pairwise removal, evidence-control, seed-replication, and matched-architecture studies. Section E examines allocation, interference, and portability. Section F presents the exploratory sequence-composition experiment, and Section G documents the retrospective weight analyses.

Table~\ref{tab:studies} expands the study summary of the main text: for each of the five studies it states what varies, which reference the stale result is compared with and how it is scored, and what the comparison can and cannot identify.
\begin{table}[!htbp]
\centering\small
\caption{How each study constrains the interpretation of removal. A history is an ordered pair of programs in S2--S5; the checks of S1 are transitions of one longer script.}
\label{tab:studies}
\begin{tabular}{@{}l>{\raggedright\arraybackslash}p{3.1cm}>{\raggedright\arraybackslash}p{3.8cm}>{\raggedright\arraybackslash}p{5.0cm}@{}}
\toprule
Study & What varies & Reference and scoring & What the comparison identifies \\
\midrule
S1 Lifecycle & One script under six growth, protection, and removal policies & All surviving requests reinstalled on a second machine after each checked removal; weights, ownership, and decisions compared & Recovery of intermediate states and decisions when the suffix can hold more than one request \\
\addlinespace
S2 Pair screen & All 90 ordered noise--contrast pairs on seed-100 ViT-Lite & Survivor installed alone on the base; 12{,}000 development predictions in three conditions & How often stale removal changes behavior under the normal evidence rule; parent weights and sampled evidence change together \\
\addlinespace
S3 Evidence controls & Two evidence draws for 11 programs; then five \pname{N2} and nine \pname{C1} histories with evidence fixed & Reseeding on the unchanged base; then fresh against stale under one evidence snapshot (\pname{N2}: development images, \pname{C1}: test images) & Sensitivity to one evidence redraw, and the effect of the weight context alone \\
\addlinespace
S4 Seed replication & The same 14 histories on ViT-Lite seeds 101--104 & Fresh against stale target accuracy on 10{,}000 test images & Recurrence of severe losses in named histories across trained bases \\
\addlinespace
S5 Matched architectures & All 30 eligible histories on seed-100 ResNet-20 and ViT-Lite & Survivor installed alone, stale removal, and the public \texttt{uninstall} on each base; 10{,}000 test images & Exactness on both networks and the paired sign of each accuracy effect within the compatible programs \\
\bottomrule
\end{tabular}
\end{table}

\subsection{Networks, Data, and Runtime}

The seed-100 ViT-Lite-7/4 noise and contrast instances (\texttt{i00802425}, \texttt{i3eb3fc78}) share the same checkpoint. The corresponding ResNet-20 instances are \texttt{id14b4f0b} and \texttt{i1bf0c953}. Four additional ViT-Lite checkpoints use training seeds 101--104. Archived evidence and prediction fields are specific to each checkpoint and corruption, while the underlying weights are shared across conditions within each checkpoint.

The benchmark provides disjoint evidence, checking, and selection splits, with 4{,}000 selection images per condition. Clean, noise, and contrast predictions correspond to three presentations of the same selection split. Held-out evaluation uses the official CIFAR-10 test set and the benchmark's severity-five transformations: contrast scaling of 0.15 relative to channel means and Gaussian noise with standard deviation 0.10 (test seed 1004). No exact byte duplicates were found between test and training/development images or within the test set. Visual near-duplicates were not assessed.

The host is a DGX Spark with 128 GB unified memory, Python 3.12.3, NumPy 2.5.5, and PyTorch 2.15.0. The matched study uses four CPU workers. For each evaluated state, scoring is checked against native-forward predictions on the first 32 task images, with native scoring used upon disagreement. Frozen updates, model and image hashes, protocol digests, and source-file hashes accompany the matched results. All experiments use archived program sources without modification.

Table~\ref{tab:names} maps the short program names used in the main text to the archived WeightCode session identifiers. \pname{E1}--\pname{E3} appear only in the portability panel of Section~E. Each editor sees its original standard, unlabeled, rule-based or no-data view. In fixed-evidence studies, ``fixed'' includes the prediction fields visible to that program on that base.
\begin{table}[!htbp]
\centering\small
\caption{Program names and archived session identifiers.}
\label{tab:names}
\begin{tabular}{llll@{\hspace{2em}}llll}
\toprule
Name & Session & Target & Family & Name & Session & Target & Family \\
\midrule
\pname{N1} & \texttt{sc918e11} & noise & MLP units & \pname{N8} & \texttt{s91f190d} & noise & first layer \\
\pname{N2} & \texttt{scb92c3e} & noise & MLP units & \pname{N9} & \texttt{s6b35512} & noise & first layer \\
\pname{N3} & \texttt{s92ca011} & noise & MLP units & \pname{C1} & \texttt{s760cb52} & contrast & MLP units \\
\pname{N4} & \texttt{s63b6ad7} & noise & MLP units & \pname{C2} & \texttt{s0ff673c} & contrast & MLP units \\
\pname{N5} & \texttt{s33d938a} & noise & MLP units & \pname{C3} & \texttt{s7ae7d10} & contrast & MLP units \\
\pname{N6} & \texttt{s4253319} & noise & first layer & \pname{C4} & \texttt{sac08e9e} & contrast & first layer \\
\pname{N7} & \texttt{s60d9b1e} & noise & first layer & \pname{C5} & \texttt{sfeb1cbc} & contrast & first layer \\
\midrule
\pname{E1} & \texttt{s3db1409} & \multicolumn{2}{l}{portability panel only} & \pname{E2}, \pname{E3} & \multicolumn{3}{l}{\texttt{scf16f7f}, \texttt{sf45990d} (portability panel only)} \\
\bottomrule
\end{tabular}
\end{table}

\subsection{Replay Implementation and Reference State}

The log stores effective updates in float64. Materialization sequentially accumulates these updates from the base and rounds the result to float32. In ViT-Lite, masking operates on occupied MLP input rows, bias entries, and output columns. Admission checks enforce the original session's tensor eligibility rules, changed-entry fractions, and relative Frobenius-norm limits against the current parent state.

Uninstallation discards all stale suffix updates before successor execution. Ordinary refusals leave the accepted state unchanged, whereas unexpected exceptions restore the saved log. Lifecycle verification compares parameter bytes, unit assignments, memory maps, and suffix outcomes. Under the matched no-protection policy, the audit also compares program identifiers, raw update hashes, declared dependencies, recorded units, and admission outcomes, including errors. 

Theorem~\ref{thm:replay} requires state equality at every suffix position. Independent execution of successors against the restored prefix would neglect sequential dependencies, including competing unit allocations. Furthermore, historically rejected requests are excluded from replay; reconsidering them would require a complete submission log and an explicit resubmission policy.

\subsection{Reproducing the Results}

From the experiment directory, \texttt{bash run\_revision.sh paper} generates figures and tables from saved results and compiles the manuscript and its supplement. The modes \texttt{lifecycle}, \texttt{seed-pilot}, \texttt{n2-fixed-evidence}, \texttt{c1-test-replication}, \texttt{cross-seed-replication}, and \texttt{resnet-removal} execute the corresponding experiments. The parent workspace provides the archived environment, models, source code, and datasets. Seed-100 single-successor controls additionally use cached standalone updates. The protocol descriptions below identify the records required to inspect results without re-executing programs.

\section{Lifecycle, Pairwise Removal, and Evidence Sensitivity}

\subsection{Exactness and Resource Consumption}

The seed-100 lifecycle comprises the requests $+\pname{N1}$, $+\pname{C1}$, $+\pname{N2}$, $-\pname{N1}$, $+\pname{C3}$, $-\pname{C1}$, $+\pname{C2}$, $+\pname{N1}$, and $+\pname{C3}$, followed by removal of all remaining programs in reverse order. Duplicate installations are skipped, and refusals may alter the number of subsequent removals. Each removal is compared with an independently constructed reference under identical allocation and admission policies.

Both drop configurations reproduce the reference only at final cleanup, demonstrating the insufficiency of end-state verification. Table~\ref{tab:cost} reports cumulative replay times. Log storage includes numerical update arrays but excludes the base model, execution environment, and evidence archive.

\begin{table}[!htbp]
\centering
\small
\caption{Intermediate states equal to fresh replay, total replay wall time excluding oracle verification, and peak bytes of logged delta arrays.}
\label{tab:cost}
\vskip 0.05in
\resizebox{\ifdim\width>\linewidth\linewidth\else\width\fi}{!}{%
\begin{tabular}{lrrr}
\toprule
Policy & Exact & Seconds & MiB \\
\midrule
no growth or replay & 1/6 & 0.0 & 21.8 \\
growth alone & 1/6 & 0.0 & 22.2 \\
replay alone & 6/6 & 180.9 & 19.8 \\
growth and replay & 6/6 & 194.4 & 25.7 \\
growth, replay, mask & 6/6 & 194.6 & 25.7 \\
growth, replay, reject & 5/5 & 162.2 & 21.4 \\
\bottomrule
\end{tabular}
}
\end{table}

\subsection{Pairwise Removal and Evidence Sensitivity}

We execute each of the 14 programs twice on the seed-100 base and evaluate all 90 ordered noise--contrast pairs. Successor evidence is regenerated on the edited parent using its standard sampling rule, which depends on the parameter hash and influences example selection. Consequently, stale-versus-fresh disagreements include both weight- and evidence-mediated effects. Replay equivalence in this screen is inferred from repeated standalone execution; the public uninstallation operation is independently verified in the lifecycle and matched studies. Table~\ref{tab:uninstall} reports stale-removal and in-place-undo results.

\begin{table}[!htbp]
\centering
\small
\caption{Inexact counts parameter mismatches with fresh installation. Disagree counts histories with any different prediction. Median and maximum count disagreements among 12,000 development predictions per history.}
\label{tab:uninstall}
\vskip 0.05in
\resizebox{\ifdim\width>\linewidth\linewidth\else\width\fi}{!}{%
\begin{tabular}{lcccc}
\toprule
Removal & Inexact & Disagree & Median & Max \\
\midrule
In-place undo, one program & 13/14 & 0/14 & 0 & -- \\
In-place undo of $A$ under $B$ & 89/90 & 88/90 & 402 & 11,142 \\
Log, drop $A$ (no relink) & 88/90 & 88/90 & 402 & 11,142 \\
\bottomrule
\end{tabular}
}
\end{table}

The three survivors using no sampled evidence exhibit prediction disagreements in all 15 histories (median: 321). To assess sampling sensitivity, each of the 11 evidence-sampling programs is executed on the unchanged base with two independent evidence draws. For ten programs, reseeding produces fewer disagreements than their historical median under stale removal. The exception, \pname{N7}, changes 572 predictions under reseeding compared with a historical median of 234 (Table~\ref{tab:seed-pilot}). These comparisons provide one observed reseeding contrast per program rather than estimates of their sampling-variation distributions.

\begin{table}[!htbp]
\centering
\small
\caption{Evidence sensitivity on the unchanged base. Reseed counts prediction disagreements between evidence seeds 41 and 42 on the same 12,000 images. History is the median stale-drop count for the same successor across its original predecessors. The last three columns score the 4,000 target-condition images going from seed 41 to 42.}
\label{tab:seed-pilot}
\vskip 0.05in
\resizebox{\ifdim\width>\linewidth\linewidth\else\width\fi}{!}{%
\begin{tabular}{lrrrrr}
\toprule
Successor & Reseed & History & Correct to wrong & Wrong to correct & Net (pp) \\
\midrule
N1 & 15 & 329 & 0 & 3 & +0.075 \\
N2 & 19 & 1166 & 5 & 8 & +0.075 \\
N3 & 330 & 553 & 83 & 112 & +0.725 \\
N6 & 14 & 587 & 4 & 1 & -0.075 \\
N7 & 572 & 234 & 24 & 195 & +4.275 \\
N8 & 0 & 478 & 0 & 0 & +0.000 \\
C1 & 6 & 491 & 2 & 3 & +0.025 \\
C2 & 436 & 1426 & 130 & 151 & +0.525 \\
C3 & 105 & 227 & 35 & 17 & -0.450 \\
C4 & 0 & 242 & 0 & 0 & +0.000 \\
C5 & 3 & 317 & 2 & 0 & -0.050 \\
\bottomrule
\end{tabular}
}
\end{table}

\FloatBarrier

\section{Fixed-Evidence Controls and Cross-Seed Replication}

\subsection{Seed-100 Fixed-Evidence Controls}

Following the reseeding pilot, \pname{N2} was selected for fixed-evidence evaluation on 4{,}000 noise-selection images. Fresh accuracy reaches 65.80\%, with a mean stale-removal gap of 10.95 pp across five contrast predecessors. Clean-accuracy differences do not exceed 0.075 pp. The 95\% confidence intervals are computed from paired per-image correctness differences using the normal approximation ($\pm1.96$ standard errors), assuming independent images and conditioning on the evaluated histories.

\begin{table}[!htbp]
\centering
\small
\caption{N2 on 4,000 Gaussian-noise images after deleting each predecessor at zero growth. Lost and gained count correct predictions lost or gained by keeping the stale write. The gap is fresh minus stale accuracy in percentage points. Intervals are marginal, approximate 95\% paired normal intervals over images for each fixed pair. All rows reuse the same images and fresh N2 reference.}
\label{tab:sup-n2}
\vskip 0.05in
\resizebox{\ifdim\width>\linewidth\linewidth\else\width\fi}{!}{%
\begin{tabular}{lrrrr}
\toprule
Predecessor & Lost & Gained & Gap (pp) & 95\% interval (pp) \\
\midrule
C1 & 773 & 116 & +16.425 & [15.06, 17.79] \\
C2 & 79 & 27 & +1.300 & [0.80, 1.80] \\
C3 & 407 & 105 & +7.550 & [6.47, 8.63] \\
C4 & 667 & 108 & +13.975 & [12.68, 15.27] \\
C5 & 725 & 105 & +15.500 & [14.17, 16.83] \\
\bottomrule
\end{tabular}
}
\end{table}

Program \pname{C1} was selected as the first contrast program, with all nine noise predecessors specified before test scoring, although development and pilot outcomes were already available. Its complete base evidence was fixed, the archived standalone state reproduced, and candidate updates frozen before test evaluation. Six predecessor states matched their published counterparts; the remaining three cached raw updates were independently regenerated. Edit-limit checks introduced after scoring the first pair confirmed that all histories satisfied the applicable limits.

For the prespecified equal-weight mean, paired correctness differences are averaged across the nine histories within each image before interval estimation. This preserves dependencies arising from shared reference predictions and labels. The resulting interval in Table~\ref{tab:sup-c1} quantifies image-level uncertainty for the selected histories rather than variability across alternative predecessors.

\begin{table}[!htbp]
\centering
\small
\caption{Fixed-evidence removal on C1. Each row scores the same \cOneN{} official test images. On contrast, fresh C1 scored \cOneFresh\%. Disagree counts changed predictions, and lost and gained count correct predictions lost or gained by keeping the stale write. Gaps are fresh minus stale accuracy in percentage points. Row intervals are pointwise paired 95\% intervals over images. The equal-weight contrast mean is $\cOneGain$ (95\% interval $[\cOneLow,\cOneHigh]$) and the mean clean gap is $\cOneClean$.}
\label{tab:sup-c1}
\vskip 0.05in
\resizebox{\ifdim\width>\linewidth\linewidth\else\width\fi}{!}{%
\begin{tabular}{lrrrrrrr}
\toprule
Predecessor & Disagree & Lost & Gained & Stale (\%) & Gap (pp) & 95\% interval (pp) & Clean gap (pp) \\
\midrule
N1 & 8974 & 6686 & 180 & 11.19 & +65.06 & [+64.05, +66.07] & +50.69 \\
N2 & 21 & 6 & 10 & 76.29 & -0.04 & [-0.12, +0.04] & +0.00 \\
N3 & 9118 & 6817 & 174 & 9.82 & +66.43 & [+65.43, +67.43] & +73.64 \\
N4 & 2158 & 1171 & 438 & 68.92 & +7.33 & [+6.56, +8.10] & +0.10 \\
N5 & 174 & 59 & 57 & 76.23 & +0.02 & [-0.19, +0.23] & +0.00 \\
N6 & 405 & 180 & 116 & 75.61 & +0.64 & [+0.30, +0.98] & +0.08 \\
N7 & 109 & 45 & 31 & 76.11 & +0.14 & [-0.03, +0.31] & -0.02 \\
N8 & 262 & 117 & 67 & 75.75 & +0.50 & [+0.23, +0.77] & +0.08 \\
N9 & 333 & 157 & 96 & 75.64 & +0.61 & [+0.30, +0.92] & -0.08 \\
\bottomrule
\end{tabular}
}
\end{table}

\subsection{Replication Across Trained Bases}

For ViT-Lite seeds 101--104, the five \pname{N2} and nine \pname{C1} histories and the 10-pp severity threshold were specified before scoring. Base-specific evidence and prediction fields were frozen and hash-verified. All histories and reference installations satisfied the applicable session limits and were evaluable. Paired fresh and stale accuracies were computed on identical test images after freezing the updates.

Table~\ref{tab:sup-cross-seed} reports all 56 gaps, including 12/36 severe \pname{C1} losses and 7/20 severe \pname{N2} losses. These 19 events concentrate in a small subset of recurring histories. Comparisons with the seed-100 \pname{N2} diagnostic additionally involve a transition from development to test images.

\begin{table}[!htbp]
\centering
\small
\caption{Fresh minus stale target accuracy (percentage points) on 10,000 CIFAR-10 test images for four additional ViT-Lite bases. N2 targets Gaussian noise and C1 targets contrast. Each eligible cell describes deletion of the indicated predecessor with the successor evidence fixed on that base. Bold entries meet the prespecified 10-point loss threshold. The last column counts severe cases over evaluable bases for that history. The bottom row counts severe cases over evaluable histories for each base.}
\label{tab:sup-cross-seed}
\vskip 0.05in
\resizebox{\ifdim\width>\linewidth\linewidth\else\width\fi}{!}{%
\begin{tabular}{llrrrrr}
\toprule
Removed & Survives & Seed 101 & Seed 102 & Seed 103 & Seed 104 & Severe / evaluable \\
\midrule
C1 & N2 & +9.71 & \textbf{+13.22} & \textbf{+14.09} & \textbf{+12.20} & 3/4 \\
C2 & N2 & +0.20 & +0.06 & +0.18 & +0.21 & 0/4 \\
C3 & N2 & -0.37 & +4.55 & +3.62 & +3.77 & 0/4 \\
C4 & N2 & +7.49 & +9.41 & \textbf{+11.29} & +9.38 & 1/4 \\
C5 & N2 & \textbf{+19.26} & +4.92 & \textbf{+18.89} & \textbf{+12.87} & 3/4 \\
N1 & C1 & \textbf{+60.45} & \textbf{+64.24} & \textbf{+65.18} & \textbf{+67.01} & 4/4 \\
N2 & C1 & -0.01 & -0.03 & +0.02 & -0.03 & 0/4 \\
N3 & C1 & \textbf{+65.91} & \textbf{+63.50} & \textbf{+67.05} & \textbf{+68.49} & 4/4 \\
N4 & C1 & \textbf{+15.53} & \textbf{+28.08} & \textbf{+12.99} & \textbf{+12.45} & 4/4 \\
N5 & C1 & +0.17 & +0.02 & +0.00 & +0.11 & 0/4 \\
N6 & C1 & +0.29 & +0.71 & +0.31 & +0.90 & 0/4 \\
N7 & C1 & +0.05 & +0.21 & +0.06 & +0.07 & 0/4 \\
N8 & C1 & +0.10 & +0.43 & +0.30 & +0.48 & 0/4 \\
N9 & C1 & +0.16 & +0.86 & +0.47 & +0.06 & 0/4 \\
\midrule
Severe / evaluable &  & 4/14 & 4/14 & 6/14 & 5/14 &  \\
\bottomrule
\end{tabular}
}
\end{table}

Table~\ref{tab:thresholds} provides a retrospective threshold-sensitivity analysis; only the 10-pp threshold was prespecified.

\begin{table}[!htbp]
\centering\small
\caption{Histories in which stale removal cost at least the given accuracy. Ten points was prespecified; the other cutoffs are retrospective.}
\label{tab:thresholds}
\begin{tabular}{@{}rccc@{}}
\toprule
Loss $g\ge$ & Focal ViT (S4) & Matched ResNet (S5) & Matched ViT (S5) \\
\midrule
2 pp & 27/56 & 1/30 & 1/30 \\
5 pp & 23/56 & 0/30 & 0/30 \\
\textbf{10 pp} & \textbf{19/56} & \textbf{0/30} & \textbf{0/30} \\
20 pp & 9/56 & 0/30 & 0/30 \\
50 pp & 8/56 & 0/30 & 0/30 \\
\bottomrule
\end{tabular}
\end{table}

\FloatBarrier

\clearpage
\section{Matched Cross-Architecture Removal}

\subsection{Program Selection and Evaluation Protocol}

The matched cohort comprises programs from the original 14-program cohort that modified at least one parameter in the historical ResNet-20 standalone audit. Eligibility was determined before paired evaluation, yielding eight programs and 30 ordered histories. Both architectures use seed-100 checkpoints, architecture-specific evidence, identical program sources, and identical severity-five test images.

For each history, programs $A$ and $B$ are installed sequentially and the accepted log is saved. Stale removal and deterministic replay are evaluated against an independent installation of $B$ alone. All 16 standalone and 60 paired installations were admitted and produced non-empty updates. The protocol would also have retained empty updates and refusals had they occurred.

The unedited ResNet-20 achieves 23.71\% noise and 24.77\% contrast accuracy, compared with 34.68\% and 58.80\% for ViT-Lite. Every standalone program improves its target accuracy (Table~\ref{tab:matched-solo}). Thus, the absence of severe losses is observed among effective, non-empty edits.

\begin{table}[!htbp]
\centering
\small
\caption{Fresh target accuracy, gain over the unedited base, and number of changed parameter entries for each standalone editor.}
\label{tab:matched-solo}
\vskip 0.05in
\resizebox{\ifdim\width>\linewidth\linewidth\else\width\fi}{!}{%
\begin{tabular}{llrrrrrr}
\toprule
Program & Target & ResNet (\%) & ViT (\%) & ResNet gain & ViT gain & ResNet entries & ViT entries \\
\midrule
N6 & Noise & 44.33 & 47.23 & +20.62 & +12.55 & 432 & 13,056 \\
N7 & Noise & 28.80 & 39.24 & +5.09 & +4.56 & 432 & 12,544 \\
N4 & Noise & 26.62 & 53.19 & +2.91 & +18.51 & 432 & 34,304 \\
N9 & Noise & 30.65 & 44.22 & +6.94 & +9.54 & 442 & 12,298 \\
C3 & Contrast & 32.78 & 68.31 & +8.01 & +9.51 & 432 & 97,792 \\
N8 & Noise & 43.07 & 44.98 & +19.36 & +10.30 & 432 & 12,544 \\
C4 & Contrast & 38.59 & 68.56 & +13.82 & +9.76 & 432 & 12,288 \\
C5 & Contrast & 35.46 & 70.19 & +10.69 & +11.39 & 432 & 112,640 \\
\bottomrule
\end{tabular}
}
\end{table}

\subsection{Prediction-Level Evaluation}

Table~\ref{tab:matched-pairs} reports each survivor's target accuracy under identical removal requests across architectures. Fresh accuracy is constant for a given survivor and architecture and is listed in Table~\ref{tab:matched-solo}. Stale accuracy varies with the predecessor.

The lost count $L$ denotes images correctly classified only by the fresh model, whereas the gained count $W$ denotes images correctly classified only by the stale model. For 10{,}000 test images, the accuracy gap in percentage points is $g=(L-W)/100$. The disagreement count $D$ may exceed $L+W$ because predictions can change between incorrect classes.

\subsection{Magnitude and Localization of Stale Effects}

On ResNet-20, median accuracy gaps are $+0.82$ pp for contrast survivors and $-3.21$ pp for noise survivors, with a median of 370 prediction disagreements. The largest positive gap (2.03 pp) comprises 229 lost and 26 gained predictions. The largest disagreement count (3{,}011) instead favors the stale model. Fresh and stale parameters differ only in the first convolution in 27 histories, with the remaining three additionally differing in classifier bias.

On ViT-Lite, median gaps are $+0.55$ pp for contrast survivors and $-1.56$ pp for noise survivors. The three sign reversals relative to ResNet-20 involve \pname{C3}, \pname{C4}, and \pname{C5} preceding \pname{N4}. Identifying the architectural factors responsible requires further intervention.

All 60 replay comparisons reproduce the independent reference. The record \texttt{exp1\_resnet\_removal.json} contains per-history hashes, replay logs, and admission outcomes.

{\setlength{\tabcolsep}{4pt}\begin{table}[!htbp]
\centering
\small
\caption{Paired test results on the two seed-100 models. Accuracy is in percent and the gap is fresh minus stale in percentage points. The horizontal divider separates contrast survivors (top) from noise survivors (bottom).}
\label{tab:matched-pairs}
\vskip 0.05in
\resizebox{\ifdim\width>\linewidth\linewidth\else\width\fi}{!}{%
\begin{tabular}{llrrrrr@{\hspace{1.5em}}rrrrr}
\toprule
 & & \multicolumn{5}{c}{ResNet-20} & \multicolumn{5}{c}{ViT-Lite} \\
\cmidrule(lr){3-7}\cmidrule(lr){8-12}
Removed & Survivor & Stale & Gap & Disagree & Lost & Gained & Stale & Gap & Disagree & Lost & Gained \\
\midrule
N4 & C3 & 32.70 & +0.08 & 49 & 17 & 9 & 68.25 & +0.06 & 39 & 18 & 12 \\
N4 & C4 & 38.47 & +0.12 & 79 & 24 & 12 & 68.46 & +0.10 & 140 & 51 & 41 \\
N4 & C5 & 35.43 & +0.03 & 77 & 21 & 18 & 66.88 & +3.31 & 1174 & 591 & 260 \\
N6 & C3 & 31.96 & +0.82 & 239 & 104 & 22 & 66.99 & +1.32 & 557 & 238 & 106 \\
N6 & C4 & 37.25 & +1.34 & 404 & 169 & 35 & 68.01 & +0.55 & 193 & 93 & 38 \\
N6 & C5 & 34.29 & +1.17 & 358 & 157 & 40 & 69.54 & +0.65 & 180 & 98 & 33 \\
N7 & C3 & 32.65 & +0.13 & 82 & 28 & 15 & 68.22 & +0.09 & 20 & 13 & 4 \\
N7 & C4 & 38.11 & +0.48 & 141 & 62 & 14 & 68.37 & +0.19 & 79 & 36 & 17 \\
N7 & C5 & 35.21 & +0.25 & 122 & 45 & 20 & 69.93 & +0.26 & 51 & 33 & 7 \\
N8 & C3 & 32.02 & +0.76 & 227 & 98 & 22 & 66.94 & +1.37 & 410 & 195 & 58 \\
N8 & C4 & 37.41 & +1.18 & 382 & 154 & 36 & 68.12 & +0.44 & 167 & 78 & 34 \\
N8 & C5 & 34.40 & +1.06 & 336 & 144 & 38 & 69.69 & +0.50 & 142 & 79 & 29 \\
N9 & C3 & 31.42 & +1.36 & 317 & 158 & 22 & 66.83 & +1.48 & 428 & 207 & 59 \\
N9 & C4 & 36.56 & +2.03 & 470 & 229 & 26 & 67.77 & +0.79 & 240 & 122 & 43 \\
N9 & C5 & 33.78 & +1.68 & 408 & 198 & 30 & 69.21 & +0.98 & 240 & 137 & 39 \\
\midrule
C3 & N4 & 27.09 & -0.47 & 121 & 8 & 55 & 51.71 & +1.48 & 402 & 203 & 55 \\
C3 & N6 & 47.72 & -3.39 & 1954 & 251 & 590 & 48.52 & -1.29 & 314 & 22 & 151 \\
C3 & N7 & 30.26 & -1.46 & 356 & 18 & 164 & 39.54 & -0.30 & 105 & 12 & 42 \\
C3 & N8 & 47.34 & -4.27 & 1821 & 204 & 631 & 46.15 & -1.17 & 311 & 28 & 145 \\
C3 & N9 & 33.06 & -2.41 & 593 & 38 & 279 & 45.22 & -1.00 & 237 & 14 & 114 \\
C4 & N4 & 27.41 & -0.79 & 205 & 12 & 91 & 52.20 & +0.99 & 583 & 232 & 133 \\
C4 & N6 & 47.54 & -3.21 & 3011 & 487 & 808 & 52.03 & -4.80 & 1061 & 93 & 573 \\
C4 & N7 & 31.14 & -2.34 & 606 & 31 & 265 & 40.80 & -1.56 & 455 & 41 & 197 \\
C4 & N8 & 47.77 & -4.70 & 2830 & 388 & 858 & 48.37 & -3.39 & 878 & 84 & 423 \\
C4 & N9 & 34.93 & -4.28 & 1040 & 65 & 493 & 48.17 & -3.95 & 874 & 59 & 454 \\
C5 & N4 & 27.24 & -0.62 & 163 & 11 & 73 & 52.87 & +0.32 & 562 & 195 & 163 \\
C5 & N6 & 47.76 & -3.43 & 2435 & 354 & 697 & 52.28 & -5.05 & 1116 & 96 & 601 \\
C5 & N7 & 30.77 & -1.97 & 492 & 26 & 223 & 40.94 & -1.70 & 481 & 44 & 214 \\
C5 & N8 & 47.77 & -4.70 & 2273 & 277 & 747 & 48.64 & -3.66 & 939 & 90 & 456 \\
C5 & N9 & 33.88 & -3.23 & 801 & 53 & 376 & 48.22 & -4.00 & 919 & 66 & 466 \\
\bottomrule
\end{tabular}
}
\end{table}
}
\FloatBarrier

\section{Allocation, Interference, and Portability}

\subsection{Function-Preserving Allocation and Prediction Stability}

For an MLP block $W_2\sigma(W_1h+b_1)+b_2$, appending rows to $W_1$ and $b_1$ and zero columns to $W_2$ preserves its output under exact arithmetic. Applying this construction throughout the network preserves its function. The implementation also zero-initializes the new input rows and biases, ensuring silent GELU units. Numerical verification on 200 images enforces a maximum absolute logit deviation of $10^{-4}$; all recorded checks yielded zero deviation. Table~\ref{tab:memory} illustrates allocated-unit and shared-write records.

\begin{table}[!htbp]
\centering
\small
\caption{Allocated MLP units and shared writes before the first removal in the grown transformer. The stem is the first layer and b$k$ identifies the block containing an output bias.}
\label{tab:memory}
\vskip 0.05in
\resizebox{\ifdim\width>\linewidth\linewidth\else\width\fi}{!}{%
\begin{tabular}{lrl}
\toprule
Program & Units & Shared tensors written \\
\midrule
N1 & 6 & b2.linear2, b4.linear2, b6.linear2 \\
C1 & 8 & b2.linear2, stem \\
N2 & 8 & -- \\
free zero units & 650 & -- \\
\bottomrule
\end{tabular}
}
\end{table}

For general edits, let $F_b$ and $\widetilde F_b$ denote the original and edited blocks, including the stem and head where applicable. Define the local perturbation at the edited prefix activation as
\begin{equation}
    \delta_b=(\widetilde F_b-F_b)(\widetilde h_{b-1}(x)).
\end{equation}
Let $L_b$ bound the Lipschitz ratio of the original suffix between the corresponding block outputs, using the infinity norm on logits. Sequential replacement of original blocks by edited blocks yields the telescoping bound
\begin{equation}
    \|\widetilde f(x)-f(x)\|_\infty
    \leq \sum_b L_b\|\delta_b\|.
\end{equation}
The predicted class is preserved if this bound is smaller than half the original top-two logit margin. The suffix bounds and resulting certificate coverage were not empirically estimated.

\subsection{Capacity and Residual Interference}

The capacity sweep evaluates 30 ordered unit-program pairs under four growth settings. The maximum observed retention loss decreases from 37.6 pp without growth to 3.2 pp with 32 additional units per block (Table~\ref{tab:collisions}), although some programs continue to modify occupied units. Since growth also changes the parameter hash used for evidence sampling, isolating its contribution requires fixed-evidence width comparisons.

\begin{table}[!htbp]
\centering
\small
\caption{Allocation of $G$ zero units per MLP block before installing $B$. Overwrite counts pairs where $B$ writes units occupied by $A$. Damage is a loss exceeding two points for $A$. Retention and $\Delta B$ are changes relative to the respective standalone gains.}
\label{tab:collisions}
\vskip 0.05in
\resizebox{\ifdim\width>\linewidth\linewidth\else\width\fi}{!}{%
\begin{tabular}{rrrrrr}
\toprule
$G$ & Overwrite & Damaged & Retention (med.) & Worst & $\Delta B$ \\
\midrule
0 & 13/30 & 9 & -0.66 & -37.6 & -0.30 \\
8 & 7/30 & 5 & -0.28 & -26.2 & -0.30 \\
32 & 4/30 & 4 & -0.21 & -3.2 & -0.27 \\
96 & 3/30 & 4 & -0.10 & -3.2 & -0.39 \\
\bottomrule
\end{tabular}
}
\end{table}

\begin{table}[!htbp]
\centering
\small
\caption{Retention of $A$ regressed on the incoming standalone effect of $B$ for 30 pairs. Gap gives the mean absolute difference in points. The last two columns restrict the analysis to pairs without an overwrite.}
\label{tab:isolation}
\vskip 0.05in
\resizebox{\ifdim\width>\linewidth\linewidth\else\width\fi}{!}{%
\begin{tabular}{rrrrrrr}
\toprule
$G$ & Slope & Intercept & $r$ & Gap & No-overwrite & Gap \\
\midrule
0 & +2.20 & -3.42 & 0.33 & 5.26 & 17 & 0.82 \\
8 & +0.12 & -1.35 & 0.04 & 1.51 & 23 & 0.69 \\
32 & +0.64 & +0.03 & 0.83 & 0.63 & 26 & 0.62 \\
96 & +0.68 & +0.11 & 0.85 & 0.63 & 27 & 0.62 \\
\bottomrule
\end{tabular}
}
\end{table}

\begin{table}[!htbp]
\centering
\small
\caption{Leakage sensitivity at $G=96$. MAE in accuracy points. Both warning and observed damage use a loss exceeding two points. Each omission removes all pairs with that incoming program.}
\label{tab:warning}
\vskip 0.05in
\resizebox{\ifdim\width>\linewidth\linewidth\else\width\fi}{!}{%
\begin{tabular}{lrrrrrrr}
\toprule
Subset & $n$ & $r$ & MAE & Zero & Hits & Miss & False \\
\midrule
All & 30 & 0.85 & 0.63 & 0.80 & 4 & 0 & 1 \\
Omit C2 & 25 & 0.85 & 0.62 & 0.84 & 4 & 0 & 1 \\
Omit N5 & 27 & 0.84 & 0.70 & 0.88 & 4 & 0 & 1 \\
Omit N4 & 27 & 0.85 & 0.64 & 0.83 & 4 & 0 & 1 \\
Omit C1 & 25 & 0.56 & 0.49 & 0.45 & 0 & 0 & 0 \\
Omit C3 & 25 & 0.89 & 0.58 & 0.82 & 4 & 0 & 1 \\
Omit N3 & 27 & 0.84 & 0.64 & 0.81 & 4 & 0 & 1 \\
Omit N1 & 27 & 0.85 & 0.68 & 0.88 & 4 & 0 & 1 \\
Omit N2 & 27 & 0.85 & 0.68 & 0.89 & 4 & 0 & 1 \\
\bottomrule
\end{tabular}
}
\end{table}

Standalone leakage measures the incoming program's independent effect on the preceding program's target accuracy. Unlike the perturbation bound, it is an empirical interference proxy. At $G=96$, a standalone loss exceeding 2 pp identifies all four damaging installations with one false positive. However, all four involve incoming \pname{C1}, and excluding it yields a higher prediction error than a zero-change baseline. Table~\ref{tab:warning} quantifies this dependence on a single program.

\subsection{Program Portability}

The portability panel comprises 17 programs, including three outside the removal cohort. The harness permutes MLP hidden units, verifies unchanged base predictions, re-executes each program, and evaluates prediction agreement on 4{,}000 images. The nine programs satisfying the 99.9\% agreement threshold recover approximately 90\% of their source gain (median) on other transformer seeds, compared with approximately 93\% for the remaining eight. Thus, permutation agreement provides little discrimination in this panel. Since permutation also changes evidence sampling through the parameter hash, a fixed-evidence experiment is required to isolate equivariance.

The archived ResNet-20 audit identifies seven empty and ten non-empty edits among the 17 programs, with all non-empty edits improving target accuracy. Eight of these ten programs belong to the removal cohort and are included in the matched study. Table~\ref{tab:sup-port} reports transfer relative to source gain, which may exceed 100\%. Counts of source-code index literals conflate loop bounds and explicit parameter coordinates and provide little indication of transferability.

\begin{table}[!htbp]
\centering
\small
\caption{Prediction agreement after unit permutation, source index literals and transfer of standalone gain. Pass denotes agreement of at least 99.9\%. Both model weights and evidence selection can change under permutation.}
\label{tab:sup-port}
\vskip 0.05in
\begin{tabular}{lllrrrr}
\toprule
Program & Construction & Pass & Agreement & Index lit. & Seeds & ResNet-20 \\
\midrule
N5 & MLP units & yes & 1.0000 & 17 & 96\% & 0\% \\
N7 & first layer & yes & 0.9998 & 3 & 103\% & 117\% \\
N4 & MLP units & yes & 1.0000 & 17 & 87\% & 14\% \\
N9 & first layer & yes & 1.0000 & 6 & 88\% & 66\% \\
C1 & MLP units & yes & 0.9995 & 20 & 95\% & 0\% \\
N8 & first layer & yes & 0.9992 & 7 & 90\% & 169\% \\
C4 & first layer & yes & 1.0000 & 0 & 109\% & 133\% \\
N1 & MLP units & yes & 0.9992 & 59 & 89\% & 0\% \\
C5 & first layer & yes & 0.9990 & 16 & 89\% & 77\% \\
C2 & MLP units & no & 0.8645 & 26 & 90\% & 0\% \\
E1 & first layer & no & 0.9980 & 2 & 95\% & 98\% \\
N6 & first layer & no & 0.9978 & 8 & 90\% & 142\% \\
C3 & MLP units & no & 0.9818 & 4 & 113\% & 76\% \\
N3 & MLP units & no & 0.9620 & 26 & 92\% & 0\% \\
N2 & MLP units & no & 0.9955 & 70 & 94\% & 0\% \\
E2 & MLP units & no & 0.9850 & 36 & 81\% & 0\% \\
E3 & first layer & no & 0.9988 & 24 & 100\% & 131\% \\
\bottomrule
\end{tabular}
\end{table}

\FloatBarrier

\section{Exploratory Sequence-Composition Experiment}

\subsection{Task and Experimental Controls}

The sequence model receives two operators and a symbol sequence. The installed capability is a new substitution operator, evaluated independently and in composition with existing operators in both orders. We reconstruct the seed-100 sequence model and verify its forward hash and substitution table against the archived task. The published standalone editor fails on this reconstructed base when evaluating the square root of a negative separation margin; its published score in Table~\ref{tab:linker} corresponds to a different base. Fine-tuning baselines use 128 evidence rows, whereas the linker additionally accesses generated compositions and a teacher. These comparisons therefore do not isolate the effect of training objectives.

For the matched objective comparison, both configurations alias the new operator to the existing increment operator $M$. Given the new substitution $T$, the frozen teacher receives the transformed input $M^{-1}(T(x))$, aligning its intended first operation with the student's. One configuration matches intermediate residual states after block two, whereas the other distills output distributions. Both preserve intermediate states on existing-operator rows.

Stage two uses teacher-generated composition labels and retention targets from the corresponding stage-one model. Both configurations share writable coordinates, initialization seeds, training examples, optimization budgets, and second-stage labels. Each stage uses Adam with learning rate $3\times10^{-3}$, batch size 256, 3{,}000 steps, and retention weight 10. Training sequences have lengths 4--12. The held-out condition excludes reversal from both composition positions, although reversal remains an existing capability of the base model.

\begin{table}[!htbp]
\centering
\small
\caption{Matched objectives on one sequence base. Scores are exact match (\%). First and second give the position of the new operator. Held columns score reversal only.}
\label{tab:matched-linker}
\vskip 0.05in
\resizebox{\ifdim\width>\linewidth\linewidth\else\width\fi}{!}{%
\begin{tabular}{rllrrrrrr}
\toprule
Seed & Excluded & Training & All & First & Second & Held first & Held second & Old \\
\midrule
13 & none & interface & 93.8 & 99.3 & 88.4 & -- & -- & 99.8 \\
13 & none & output & 85.8 & 75.1 & 96.4 & -- & -- & 99.9 \\
14 & none & interface & 94.1 & 99.3 & 88.9 & -- & -- & 99.9 \\
14 & none & output & 87.9 & 76.5 & 99.3 & -- & -- & 100.0 \\
15 & none & interface & 94.8 & 98.6 & 91.0 & -- & -- & 100.0 \\
15 & none & output & 86.3 & 73.5 & 99.1 & -- & -- & 100.0 \\
13 & REV & interface & 77.2 & 75.4 & 79.1 & 0.0 & 0.0 & 82.6 \\
13 & REV & output & 75.8 & 63.0 & 88.7 & 2.5 & 0.9 & 98.7 \\
\bottomrule
\end{tabular}
}
\end{table}

\subsection{Operator Dependence and Composition Order}

Across training seeds 13--15 on the same base, intermediate-state matching improves overall exact-match accuracy on trained compositions by 7.6 pp on average. The improvement concentrates in compositions where the new operator is applied first, whereas output distillation performs better for the reverse ordering at every seed. Aggregate composition accuracy therefore combines two distinct requirements: generating an intermediate representation for a subsequent operator and processing a representation generated by a preceding operator.

With reversal held out at seed 13, intermediate-state matching solves 0/119 new-then-reversal and 0/114 reversal-then-new sequences, while existing-operator accuracy falls to 82.6\%. Output distillation retains 98.7\% existing-operator accuracy and solves 3/119 and 1/114 held-out sequences, respectively. These results are consistent with partner-specific supervision and degradation of existing capabilities; separating these effects requires controlling existing reversal performance.

Tables~\ref{tab:linker} and~\ref{tab:sup-linker} report the original comparisons and ablations. This exploratory experiment concerns composition rather than the frequency or severity of stale-removal failures.

\begin{table}[!htbp]
\centering
\small
\caption{Exact match (\%) across four sequence evaluations. Columns i and ii test the new operator alone at lengths 4--8 and 9--12. Column iii tests both composition orders and iv tests old operators. The matched comparison is in Table~\ref{tab:matched-linker}.}
\label{tab:linker}
\vskip 0.05in
\begin{tabular}{lrrrrr}
\toprule
Installation & i & ii & iii (composed) & iv (old) & Changed \\
\midrule
WeightCode program (reported, original network) & 100.0 & 92.75 & 5.95 & 100.0 & 4,465 \\
\midrule
fine-tuning, all weights & 98.8 & 18.4 & 2.4 & 88.7 & -- \\
training at the interface (embedding row) & 0.0 & 0.0 & 0.0 & 100.0 & -- \\
training one block (block 2, best) & 96.5 & 3.5 & 0.1 & 93.0 & -- \\
training at the output (block 4 + head) & 0.0 & 0.0 & 0.0 & 100.0 & -- \\
alias + adapter, label-trained & 99.9 & 81.8 & 6.2 & 91.6 & -- \\
\midrule
\textbf{linker}, first slot & 100.0 & 98.0 & 49.6 & 100.0 & 8,448 \\
\textbf{linker}, both slots & 99.9 & 97.9 & 95.3 & 99.9 & 16,832 \\
\bottomrule
\end{tabular}
\end{table}

{\setlength{\tabcolsep}{3pt}\begin{table}[!htbp]
\centering
\small
\caption{Sequence ablations by matching positions, alias, adapter blocks and width. Held-out exact match (\%) is split by new-operator position and by whether the partner maps positions or symbols.}
\label{tab:sup-linker}
\vskip 0.05in
\begin{tabular}{lllrrrrrrrr}
\toprule
Matching & Alias & Blocks & $G$ & i & ii & 1st pos. & 1st sym. & 2nd pos. & 2nd sym. & iv \\
\midrule
outputs only & SUBA & 2 & 16 & 30.8 & 3.5 & 0.6 & 99.0 & 0.0 & 0.0 & 88.4 \\
outputs only & SUBA & 1+2 & 32 & 89.5 & 87.1 & 6.0 & 100.0 & 0.0 & 0.0 & 93.6 \\
outputs only & DEC & 1+2 & 32 & 59.5 & 35.3 & 0.2 & 46.1 & 0.0 & 0.0 & 96.7 \\
outputs only & INC & 1+2 & 32 & 77.8 & 52.5 & 0.2 & 81.2 & 0.0 & 0.0 & 92.9 \\
outputs only & COMP & 1+2 & 32 & 82.8 & 78.6 & 3.8 & 100.0 & 0.2 & 0.0 & 92.9 \\
outputs only & SUBA & 1+2 & 64 & 82.7 & 74.3 & 1.2 & 100.0 & 0.4 & 0.0 & 92.0 \\
outputs + inputs & SUBA & 2 & 16 & 19.5 & 4.0 & 57.5 & 33.7 & 0.0 & 0.0 & 64.8 \\
outputs + inputs & SUBA & 1+2 & 32 & 100.0 & 99.8 & 99.8 & 100.0 & 17.2 & 0.0 & 94.0 \\
outputs + inputs & DEC & 1+2 & 32 & 100.0 & 100.0 & 100.0 & 51.7 & 18.3 & 0.0 & 95.6 \\
outputs + inputs & INC & 1+2 & 32 & 100.0 & 100.0 & 100.0 & 100.0 & 19.2 & 0.0 & 94.6 \\
outputs + inputs & COMP & 1+2 & 32 & 100.0 & 100.0 & 100.0 & 89.1 & 0.0 & 0.0 & 94.6 \\
outputs + inputs & SUBA & 1+2 & 64 & 100.0 & 100.0 & 100.0 & 99.0 & 11.8 & 0.0 & 94.5 \\
full, $\lambda$=1, first slot & INC & 1+2 & 32 & 100.0 & 98.7 & 99.8 & 100.0 & 6.6 & 0.0 & 99.8 \\
full, $\lambda$=1, both slots & INC & 1+2+3+4 & 32 & 96.4 & 98.8 & 99.0 & 99.6 & 87.3 & 95.2 & 97.7 \\
full, $\lambda$=10, first slot & INC & 1+2 & 32 & 100.0 & 98.0 & 98.2 & 100.0 & 0.0 & 0.0 & 100.0 \\
full, $\lambda$=10, both slots & INC & 1+2+3+4 & 32 & 99.9 & 97.9 & 98.2 & 100.0 & 87.1 & 95.4 & 99.9 \\
\bottomrule
\end{tabular}
\end{table}
}
\FloatBarrier

\clearpage
\section{Retrospective Weight Analysis}

\subsection{Input-Kernel Analysis}

The mechanistic analysis reuses frozen updates from the matched and four-seed studies without additional evaluation images or trained models. For the selected contrast survivor, the kernel analysis includes all five noise predecessors on each architecture. Parent kernels are materialized in float32, while centering and residual computations use float64.

The illustrated ResNet-20 kernel slice corresponds to the largest Frobenius norm of the predecessor modification, with zero-based output and input channel indices 0 and 2. Quantitative comparisons use the complete tensor and are independent of the illustrated slice.

\begin{table}[!htbp]
\centering
\small
\caption{Every matched predecessor of the contrast editor \texttt{C4}. Write difference is measured relative to the standalone write. Residual is the norm of the projection error divided by the observed write-difference norm. The gap gives fresh minus stale contrast accuracy.}
\label{tab:sup-kernel-audit}
\vskip 0.05in
\resizebox{\ifdim\width>\linewidth\linewidth\else\width\fi}{!}{%
\begin{tabular}{llrrr}
\toprule
Base & Removed & Write difference (\%) & Residual & Gap (points) \\
\midrule
ResNet-20 & \texttt{N6} & 32.80 & $3.98\times 10^{-16}$ & +1.34 \\
ResNet-20 & \texttt{N7} & 15.31 & $7.04\times 10^{-16}$ & +0.48 \\
ResNet-20 & \texttt{N4} & 8.13 & $1.07\times 10^{-15}$ & +0.12 \\
ResNet-20 & \texttt{N9} & 15.00 & $7.41\times 10^{-16}$ & +2.03 \\
ResNet-20 & \texttt{N8} & 31.29 & $4.07\times 10^{-16}$ & +1.18 \\
ViT-Lite & \texttt{N6} & 49.37 & $3.18\times 10^{-16}$ & +0.55 \\
ViT-Lite & \texttt{N7} & 26.97 & $3.74\times 10^{-16}$ & +0.19 \\
ViT-Lite & \texttt{N4} & 26.71 & $3.80\times 10^{-16}$ & +0.10 \\
ViT-Lite & \texttt{N9} & 14.64 & $5.26\times 10^{-16}$ & +0.79 \\
ViT-Lite & \texttt{N8} & 45.81 & $3.22\times 10^{-16}$ & +0.44 \\
\bottomrule
\end{tabular}
}
\end{table}

\subsection{Block-Level Localization}

The gated-editor analysis comprises all 36 \pname{C1} histories from the four-seed study. Fresh and stale update digests are verified against the original records. Stem updates are compared elementwise, and MLP units are matched by input-row indices within the same trained base. Relative block discrepancy is computed as
\begin{equation}
    d_{\mathrm{block}}=
    \frac{\|\delta_{\mathrm{stale}}-\delta_{\mathrm{fresh}}\|_2}
    {\|\delta_{\mathrm{fresh}}\|_2},
\end{equation}
where the update vectors concatenate both MLP weight tensors and both bias tensors. Shared indices quantify location overlap, whereas the discrepancy additionally captures differences in update magnitudes and directions. Unit indices are not matched across independently trained bases.

\subsection{Audit Reproduction}

Both audits can be reproduced by executing \texttt{contrast\_write\_audit.py} in the project Python environment with the matched and focal frozen-run directories, respectively, generated by the \texttt{resnet-removal} and \texttt{cross-seed-replication} modes. The resulting \texttt{contrast\_write\_audit.json} contains the ten relative residuals, 36 gated-editor records, and an illustrated kernel slice. The paper builder verifies parent-study digests before generating the corresponding figures and tables.

The threshold-sensitivity, localization, and timing analyses are retrospective summaries of completed experiments.

\begin{table}[!htbp]
\centering
\small
\caption{Localizing the C1 write on four ViT seeds. Stem gives the number with identical input-kernel writes. Shared counts the common positions among eight written MLP input rows. Block change is the norm of the stale-minus-fresh block write divided by the fresh block-write norm. Ranges span seeds.}
\label{tab:gated-trace}
\vskip 0.05in
\resizebox{\ifdim\width>\linewidth\linewidth\else\width\fi}{!}{%
\begin{tabular}{lrrrr}
\toprule
Removed & Stem equal & Shared & Block change & Gap (points) \\
\midrule
N1 & 4/4 & 7 & 0.954 to 1.175 & +60.45 to +67.01 \\
N2 & 4/4 & 8 & 0.006 to 0.013 & -0.03 to +0.02 \\
N3 & 0/4 & 6 to 7 & 1.252 to 3.054 & +63.50 to +68.49 \\
N4 & 0/4 & 0 to 2 & 1.322 to 1.398 & +12.45 to +28.08 \\
\bottomrule
\end{tabular}
}
\end{table}

\subsection{Two ways to measure the trace-law residual}
Table~\ref{tab:sup-kernel-audit} computes the prediction $(\gamma-1)P(W_{\rm stale}-W_{\rm fresh})$ from the two materialized float32 parent kernels, in float64. The residual is then at the level of double-precision rounding ($10^{-15}$). The main text reports this residual (at most $1.07\times10^{-15}$ over the ten histories). The scatter plot in the main text and the check for \pname{C5} instead predict the stale error from the \emph{logged} update $H$ of the removed program, which is the quantity a runtime could use without materializing either parent; the residual is then bounded by the single-precision rounding of the parents (at most $3.2\times10^{-7}$ over the ten histories). Both calculations use the full tensor.

\subsection{Amplification ratios}
For every matched history in which a contrast program is removed and a noise program survives, Table~\ref{tab:sup-amp} gives the least-squares ratio $c=\langle\delta_{\rm stale},\delta_{\rm fresh}\rangle/\|\delta_{\rm fresh}\|^2$ between the stale and the fresh update of the survivor's input kernel. Corollary~\ref{cor:amp} of the main text predicts $c=\gamma$ for a survivor that is homogeneous in the centered kernel, with $\gamma=1.38$ for \pname{C4} on both networks and $\gamma=1.30$ (ResNet-20) or $1.40$ (ViT-Lite) for \pname{C5}. Program \pname{C3} is not a pure centered scaling and is omitted.
\begin{table}[!htbp]
\centering\small
\caption{Least-squares ratio between the stale and the fresh input-kernel update of each noise survivor. Retrospective analysis of the frozen updates of the matched study.}
\label{tab:sup-amp}
\begin{tabular}{llrrrrrr}
\toprule
Network & Removed & $\gamma$ & \pname{N4} & \pname{N6} & \pname{N7} & \pname{N8} & \pname{N9} \\
\midrule
ResNet-20 & \pname{C4} & 1.38 & 0.979 & 1.383 & 1.385 & 1.383 & 1.380 \\
ResNet-20 & \pname{C5} & 1.30 & 0.996 & 1.302 & 1.304 & 1.303 & 1.300 \\
ViT-Lite & \pname{C4} & 1.38 & 1.191 & 1.368 & 1.380 & 1.369 & 1.380 \\
ViT-Lite & \pname{C5} & 1.40 & 1.197 & 1.395 & 1.400 & 1.395 & 1.400 \\
\bottomrule
\end{tabular}
\end{table}

\subsection{All gated-editor histories}
Table~\ref{tab:gated-trace} summarizes four predecessors of \pname{C1}; Table~\ref{tab:sup-gated-all} lists all nine on each of the four additional bases.
\begin{table}[!htbp]
\centering\small
\caption{Anatomy of the stale update of \pname{C1} after each predecessor, on ViT-Lite seeds 101--104 (in this order within each cell group). Shared: unit addresses common to the stale and fresh update (of eight). Block change: norm of the stale-minus-fresh update of block~2 relative to the fresh one. Gap: fresh minus stale contrast accuracy (pp).}
\label{tab:sup-gated-all}
\begin{tabular}{lcllll}
\toprule
Removed & Stem equal & Shared & Block change & Gap (pp) \\
\midrule
\pname{N1} & 4/4 & 7, 7, 7, 7 & 0.954, 1.175, 1.016, 1.159 & 60.45, 64.24, 65.18, 67.01 \\
\pname{N2} & 4/4 & 8, 8, 8, 8 & 0.012, 0.006, 0.013, 0.011 & $-0.01$, $-0.03$, 0.02, $-0.03$ \\
\pname{N3} & 0/4 & 6, 6, 7, 7 & 2.639, 1.252, 2.924, 3.054 & 65.91, 63.50, 67.05, 68.49 \\
\pname{N4} & 0/4 & 0, 2, 0, 0 & 1.398, 1.322, 1.388, 1.397 & 15.53, 28.08, 12.99, 12.45 \\
\pname{N5} & 0/4 & 8, 8, 7, 8 & 0.039, 0.037, 0.589, 0.027 & 0.17, 0.02, 0.00, 0.11 \\
\pname{N6} & 0/4 & 7, 6, 8, 7 & 0.498, 0.782, 0.532, 0.817 & 0.29, 0.71, 0.31, 0.90 \\
\pname{N7} & 0/4 & 8, 7, 8, 8 & 0.043, 0.660, 0.587, 0.457 & 0.05, 0.21, 0.06, 0.07 \\
\pname{N8} & 0/4 & 7, 6, 8, 8 & 0.623, 0.783, 0.644, 0.658 & 0.10, 0.43, 0.30, 0.48 \\
\pname{N9} & 0/4 & 8, 7, 8, 8 & 0.498, 0.821, 0.566, 0.691 & 0.16, 0.86, 0.47, 0.06 \\
\bottomrule
\end{tabular}
\end{table}

\subsection{Update distance and accuracy gap}
Over the 116 held-out histories (56 on the additional seeds and 60 in the matched study), the Spearman rank correlation between the relative update difference $\|\delta_{\rm stale}-\delta_{\rm fresh}\|/\|\delta_{\rm fresh}\|$ and $|g|$ is 0.549, and with the number of changed predictions $D$ it is 0.686; $D$ and $|g|$ correlate at 0.929. Restricted to the 56 seed-replication histories the first figure is 0.711, to the 36 \pname{C1} histories 0.901, and to the 60 matched histories 0.485. Among the \pname{C1} histories, the largest relative difference of a non-severe history is 0.778 and the smallest of a severe history is 0.877.

\subsection{Skip rules and replay time}
Tables~\ref{tab:skip} and~\ref{tab:suffix-time} give the counts behind the cost analysis of the main text.
\begin{table}[!htbp]
\centering
\small
\caption{Retrospective reuse decisions on 90 original histories. A miss is a skipped survivor whose stale write changed at least one measured prediction relative to fresh installation.}
\label{tab:skip}
\vskip 0.05in
\resizebox{\ifdim\width>\linewidth\linewidth\else\width\fi}{!}{%
\begin{tabular}{lrrr}
\toprule
Rule & Rerun & Skip & Miss \\
\midrule
Replay every successor & 90 & 0 & 0 \\
Skip disjoint MLP units & 13 & 77 & 75 \\
Also require disjoint shared tensors & 67 & 23 & 21 \\
\bottomrule
\end{tabular}
}
\end{table}

\begin{table}[!htbp]
\centering
\small
\caption{Time inside the replay loop by suffix length across the four replay policies. Times exclude fresh-reference verification. One length occurs just once.}
\label{tab:suffix-time}
\vskip 0.05in
\resizebox{\ifdim\width>\linewidth\linewidth\else\width\fi}{!}{%
\begin{tabular}{rrrr}
\toprule
Suffix requests & Removals & Median (s) & Range (s) \\
\midrule
0 & 15 & $<0.01$ & $<0.01$ \\
1 & 1 & 59.7 & --- \\
2 & 7 & 95.1 & 85.8--102.4 \\
\bottomrule
\end{tabular}
}
\end{table}

\end{document}